%% file: main.tex
\documentclass[]{style}

\input{preamble}

\title{MoBack: End-to-End Video Background Replacement with Versatile Guidance}

\author[1,2,\ast]{Dingbao~Shao}
\author[2,\ast,\ddagger]{Bojun~Xiong}
\author[2]{Shuai~Huang}
\author[2]{Jiawei~Lu}
\author[2]{Jun~Liang}
\author[1]{\\Ying~Tai}
\author[3]{Yunlong~Feng}
\author[1,\dagger]{Zili~Yi}
\author[2]{Jing~Li}

\affiliation[1]{Nanjing University\quad}
\affiliation[2]{Orange Team, Moku Lab, HUJING Digital Media \& Entertainment Group\\}
\affiliation[3]{Independent Researcher}

\input{sec/0_abstract}

\project{\url{https://orange-3dv-team.github.io/MoBack/}}
\date{\today}

\begin{document}
\thispagestyle{firstheader}
\maketitle

\nnfootnote{$\ast$ Equal contribution.}
\nnfootnote{$\ddagger$ Project leader.}
\nnfootnote{$\dagger$ Corresponding author.}

\begin{figure}[!ht]
  \centering
  \includegraphics[width=0.96\linewidth]{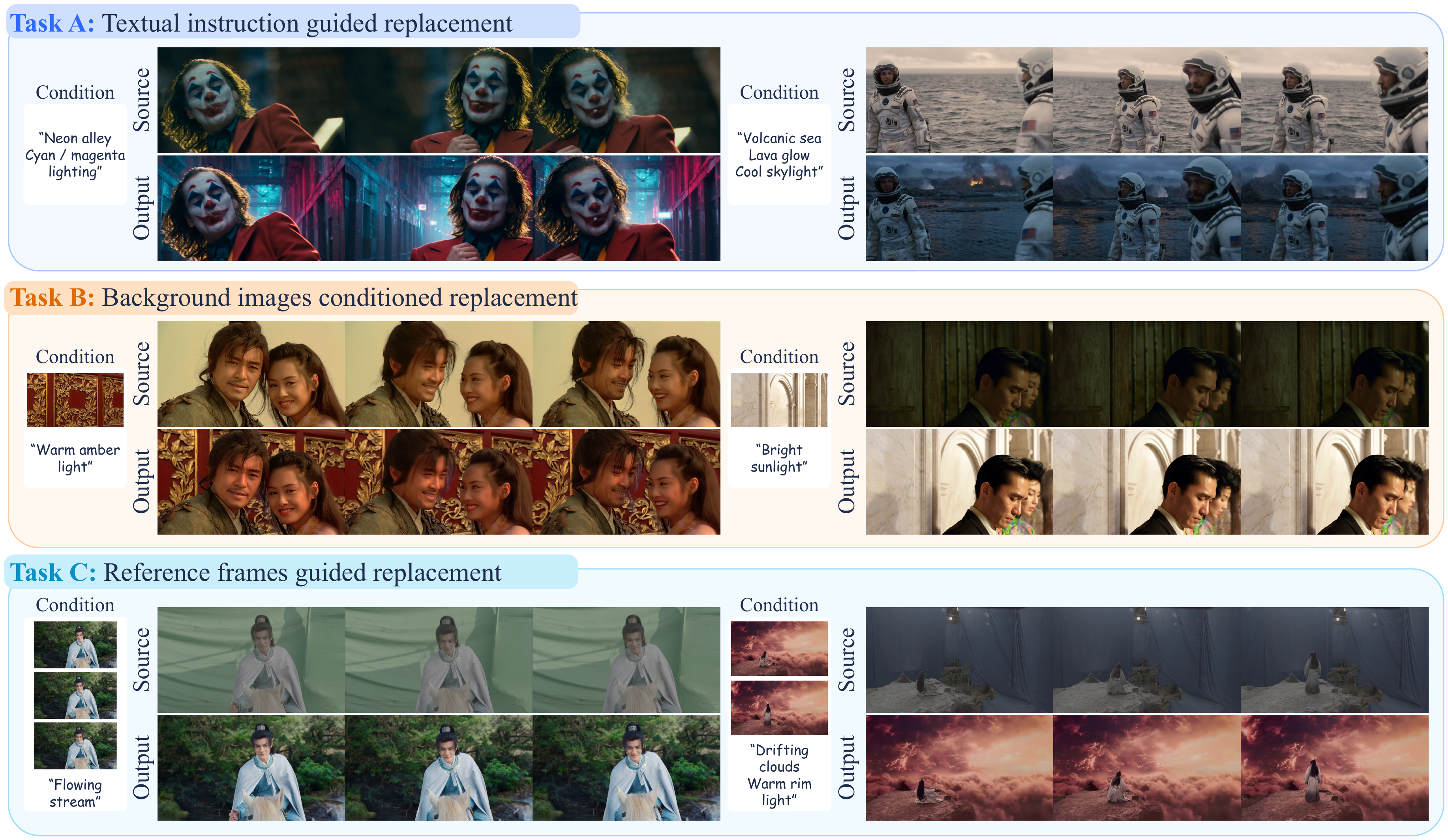}
  \caption{\textbf{MoBack enables video background replacement with versatile guidance in a unified model.} Task A uses textual instructions. Task B additionally uses a background image and Task C uses complete edited reference frames at specified frame indices. In this figure, each example shows the edited results below the input source frames, ordered from left to right, with versatile guidance shown in the condition panel. Our MoBack achieves high-quality background replacement and realistic relighting while faithfully preserving the source foreground.}
  \label{fig:teaser}
\end{figure}

\pagestyle{plain}

\input{sec/1_intro}
\input{sec/2_related_work}
\input{sec/3_method}
\input{sec/4_data}
\input{sec/5_expr}
\input{sec/6_conclusion}

{
\small
\bibliographystyle{ieeenat_fullname}
\bibliography{main}
}

\clearpage
\beginappendix
\input{sec/limitations_supplement}
\input{sec/method_supplement}
\input{sec/data_supplement}
\input{sec/experiments_supplement}
\input{sec/qualitative_supplement}

\end{document}

%% file: preamble.tex
\usepackage[utf8]{inputenc}
\usepackage[T1]{fontenc}
\usepackage{lmodern}
\usepackage{amsmath}
\usepackage{amssymb}
\usepackage{amsfonts}
\usepackage{mathtools}
\usepackage{url}
\usepackage{enumitem}
\usepackage{array}
\usepackage{tabularx}
\usepackage{makecell}
\usepackage{colortbl}
\usepackage{xspace}
\usepackage[numbers,sort&compress]{natbib}

\newcolumntype{Y}{>{\centering\arraybackslash}X}

\definecolor{tablegroup}{RGB}{240, 244, 249}
\definecolor{tableours}{RGB}{230, 240, 250}

\makeatletter
\DeclareRobustCommand\onedot{\futurelet\@let@token\@onedot}
\def\@onedot{\ifx\@let@token.\else.\null\fi\xspace}

\makeatother

\newcommand\nnfootnote[1]{%
  \begin{NoHyper}%
  \renewcommand\thefootnote{}\footnote{#1}%
  \addtocounter{footnote}{-1}%
  \end{NoHyper}%
}

\renewcommand{\paragraph}[1]{\vspace{1.5mm}\noindent\textbf{#1}\hspace{0.5em}}

\crefname{section}{Sec.}{Secs.}
\Crefname{section}{Section}{Sections}
\crefname{table}{Tab.}{Tabs.}
\Crefname{table}{Table}{Tables}
\crefname{figure}{Fig.}{Figs.}
\Crefname{figure}{Figure}{Figures}
\crefname{appendix}{App.}{Apps.}
\Crefname{appendix}{Appendix}{Appendices}

%% file: sec/0_abstract.tex
\abstract{
Video background replacement is an important part of video post-processing and editing, and plays a crucial role in the film and animation industries. Most existing methods are designed around one type of guidance, such as textual instructions, background images, or a reference first frame, and their results often fall short of practical requirements. In this paper, we propose \textbf{MoBack}, a unified video background replacement model that accepts versatile guidance, including textual instructions, background images as well as reference frames, and generates the edited video in an end-to-end manner while preserving the foreground performance. Inspired by general video editing methods, we adopt a Multi-modal Large Language Model (MLLM) to understand the source video as well as versatile conditions and guide the generation process of text-to-video Diffusion Transformer (DiT). To improve the controllability of reference image guidance, we further add two learnable embeddings to the reference image tokens: a reference type embedding that distinguishes background images from reference frames, and a subframe anchor embedding that encodes the exact frame index of each reference frame. To train and evaluate our MoBack, we construct \textbf{MoBack-100K}, a video background replacement dataset comprising 105,191 high-quality source--target pairs with versatile guidance, alongside \textbf{MoBack-Bench}, an evaluation benchmark of 150 held-out test pairs. Extensive experiments demonstrate that our MoBack replaces video backgrounds with higher quality and controllability than existing methods. The MoBack-Turbo inference code is open source. Pretrained weights and ComfyUI workflows are available through \url{https://github.com/Orange-3DV-Team/MoBack}. We will release the cleared portions of MoBack-100K and MoBack-Bench after copyright and compliance review.
}

%% file: sec/1_intro.tex
\section{Introduction}
\label{sec:intro}

High-quality video background replacement is an important step in film and animation post-production. However, replacing the original background of a source video, such as a green screen, with a dynamic and vivid scene remains challenging and labor-intensive for artists using traditional algorithms~\cite{chuang2002video,wang2005interactive,bai2009video} or professional tools. An automatic, end-to-end model for video background replacement with versatile guidance is therefore highly desirable.

With the rapid development of deep generative models~\cite{ho2020denoising, song2020denoising}, recent video generation models~\cite{wan2025wan,hong2022cogvideo,yang2025cogvideox,kong2024hunyuanvideo, wu2025hunyuanvideo} have made great progress in synthesizing high-quality and temporally coherent videos, and many subsequent works leverage these foundation models for video background replacement. However, most of them are designed around one type of conditioning signal, such as a textual instruction~\cite{zeng2026sparkle}, background images~\cite{gao2026pai}, or a reference first frame~\cite{xu2026id}, which limits their controllability across diverse demands. Moreover, many of these methods require multiple pre-processing steps on the source video rather than working in an end-to-end manner, which hinders their use in practical scenarios.

In addition, few open-source datasets are designed for video background replacement, and existing ones still suffer from limited visual quality. Representative datasets, such as OpenVE-3M~\cite{he2025openve} and Sparkle~\cite{zeng2026sparkle}, frequently exhibit static camera viewpoints, unnatural backgrounds, and blurry boundaries between foreground objects and backgrounds. As a result, models trained on them often produce unsatisfactory results.

To address the scarcity of high-quality data, we construct \textbf{MoBack-100K}, a dataset of 105,191 high-quality source--target video pairs collected from diverse sources. Building on MoBack-100K, we propose \textbf{MoBack}, an end-to-end video background replacement model that accepts versatile guidance, including textual instructions, background images, and reference frames, within a unified model. Inspired by recent general video editing methods~\cite{wei2026univideo,lin2026kiwi,mou2025instructx,yang2026omni}, we adopt a Multi-modal Large Language Model (MLLM)~\cite{bai2025qwen3} to understand the source video and the given conditions and to guide the generation process of a text-to-video (T2V) Diffusion Transformer (DiT)~\cite{wan2025wan} via the cross-attention mechanism. Specifically, we fine-tune the MLLM with LoRA~\cite{hu2021lora}, adopt the MetaQuery~\cite{pan2025transfer} structure to extract replacement information through learnable queries, and bridge the MLLM and the video DiT with a two-layer MLP connector. These modules are first aligned with the DiT via multi-task pre-training and then distilled from umT5~\cite{chung2023unimax}, the original text encoder of the T2V DiT~\cite{wan2025wan}. To further enhance the controllability of reference images, we add two learnable embeddings to the reference image tokens of the DiT: a reference type embedding that distinguishes background images from reference frames, and a subframe anchor embedding that specifies the exact frame index of each reference frame. Finally, to systematically evaluate our MoBack, we build \textbf{MoBack-Bench}, an evaluation benchmark comprising 150 test video pairs. In summary, our contributions are fourfold:
\begin{itemize}[leftmargin=*, itemsep=2pt, topsep=4pt]
\item We construct \textbf{MoBack-100K}, a high-quality dataset tailored for video background replacement, together with the benchmark \textbf{MoBack-Bench}. Following an internal copyright and compliance review, we will release the compliant portions of both to advance future research on this topic.
\item We integrate an MLLM to guide the generation process of the T2V DiT. The MLLM branch is pre-trained on multiple tasks and distilled from umT5, which improves both condition alignment and replacement quality.
\item We support multi-modal conditions within a unified model, where two learnable embeddings added to the reference image tokens further enhance controllability.
\item We propose \textbf{MoBack}, an end-to-end video background replacement model with versatile guidance. Qualitative and quantitative experiments verify its superiority over existing approaches in controllability and quality.
\end{itemize}

%% file: sec/2_related_work.tex
\section{Related Work}
\label{sec:related_work}

\subsection{Video Background Replacement}
Traditional video background replacement relies on video matting and spatio-temporal optimization, such as Bayesian video matting with bidirectional optical flow~\cite{chuang2002video}, 3D graph cuts over video volumes~\cite{wang2005interactive}, localized boundary classifiers~\cite{bai2009video}, and background modeling~\cite{barnich2010vibe}.

With the rapid development of video generative foundation models~\cite{wan2025wan,hong2022cogvideo, yang2025cogvideox,kong2024hunyuanvideo,wu2025hunyuanvideo}, recent methods build on these models instead. Lumen~\cite{zeng2025lumen} jointly relights the foreground and replaces the background according to a text description. FlowPortal~\cite{gao2026flowportal} is a training-free framework that combines a residual-corrected flow mechanism with masked condition decoupling. Sparkle~\cite{zeng2026sparkle} fine-tunes Kiwi-Edit~\cite{lin2026kiwi} for instruction-guided background replacement without architectural modifications, but its training data often exhibit unnatural backgrounds. PAI-Studio~\cite{gao2026pai} conditions on one to three background images by cloning temporal positional encodings. ID-V2V~\cite{xu2026id} takes a source video and an edited first frame as input and integrates depth sequences, surface normals, and relit facial regions. Most of these methods are designed around one type of guidance, and several require multi-stage pre-processing of the source video, which hinders their use in practical scenarios. In contrast, our MoBack supports textual instructions, background images, and reference frames in a single end-to-end model.

\subsection{Video Editing Models}
Video editing models are generally built upon pretrained video generative foundation models~\cite{wan2025wan,hong2022cogvideo, yang2025cogvideox,kong2024hunyuanvideo,wu2025hunyuanvideo}. VACE~\cite{jiang2025vace} uses a context adapter for all-in-one video editing, and in-context learning~\cite{ju2025fulldit,ye2026unified} has been applied to tasks such as camera redirection~\cite{bai2025recammaster,liu2026mocam}, character replacement~\cite{xu2026mocha}, and visual effect generation~\cite{li2025vfxmaster}. More recently, instruction-driven methods integrate Multi-modal Large Language Models (MLLMs) to understand the source video and the natural language instruction, including InstructX~\cite{mou2025instructx}, UniVideo~\cite{wei2026univideo}, Kiwi-Edit~\cite{lin2026kiwi}, and Omni-Video 2~\cite{yang2026omni}, while Editto~\cite{bai2026scaling} scales instruction-based editing with the large synthetic Ditto dataset. Recent video foundation models such as MiniMax-H3~\cite{minimax2026h3}, Bernini~\cite{liu2026bernini}, and Wan 3.0~\cite{alibaba2026wan3}, which accept reference videos and images together with text prompts, can also be prompted to replace backgrounds, but they are not tailored to this task and often change the foreground identity or motion (Sec.~\ref{sec:expr}). In contrast, our MoBack inherits the MLLM-based architecture and specializes it for background replacement with a dedicated dataset and reference embeddings.

%% file: sec/3_method.tex
\section{Method}
\label{sec:method}

\begin{figure}[t]
  \centering
  \includegraphics[width=0.96\linewidth]{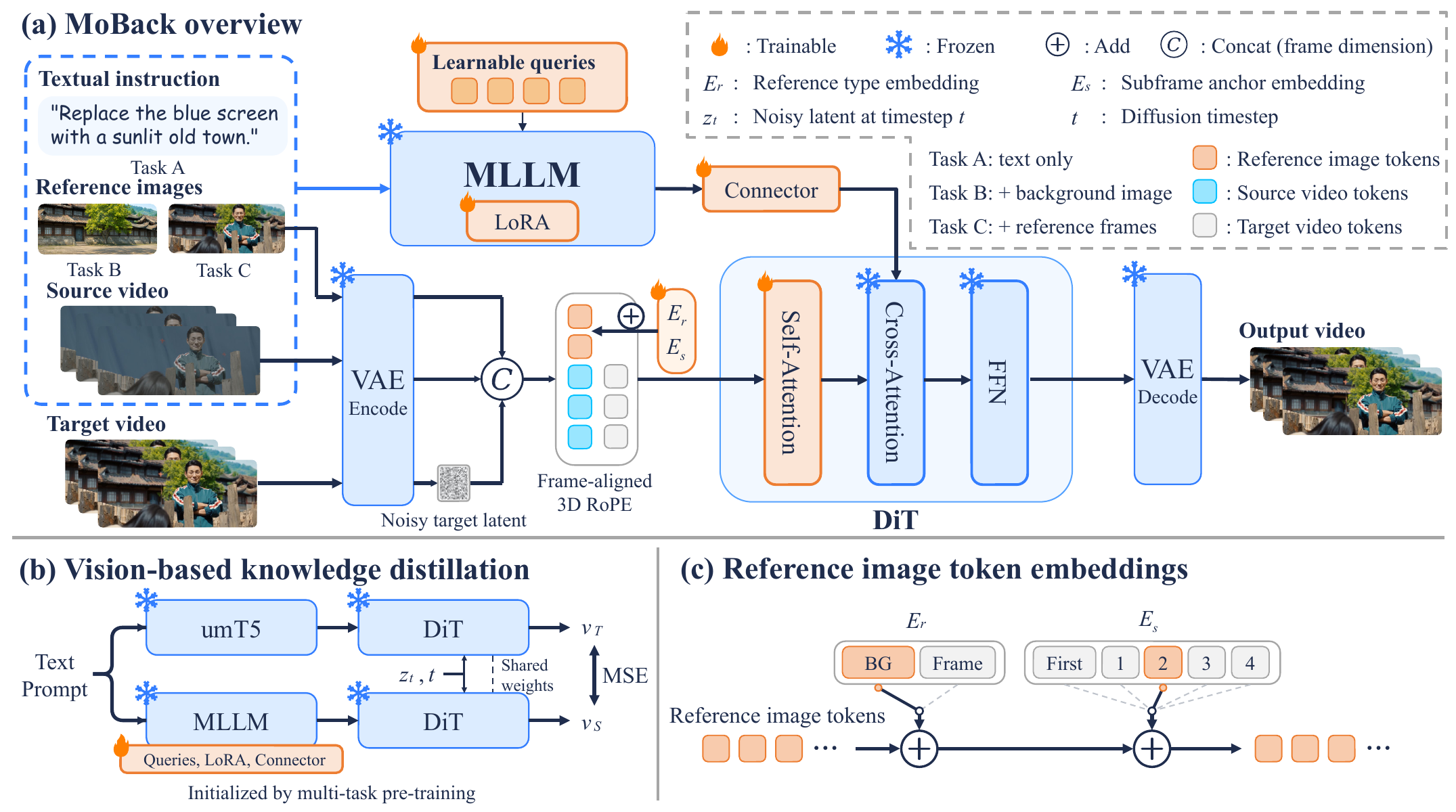}
  \caption{\textbf{Overview of MoBack.} (a) We integrate a frozen MLLM equipped with a LoRA adapter and learnable queries to encode the textual instruction, the reference images, and the source video. Then, a connector maps the query outputs to the cross-attention condition of the video DiT. The VAE latents of the reference images, the source video, and the noisy target video are concatenated along the frame dimension and denoised by the video DiT. (b) Before training on the background replacement task, the MLLM (student) is distilled from the original umT5 text encoder (teacher). (c) Both the reference type embedding $E_r$ and the subframe anchor embedding $E_s$ are added to the reference image tokens.}
  \label{fig:method}
\end{figure}

In this section, we present MoBack, an end-to-end video background replacement model with versatile guidance. An overview is shown in Fig.~\ref{fig:method}. Our MoBack is a unified model for three background replacement tasks: textual instruction guided replacement, background images conditioned replacement, and reference frames guided replacement, which we term Task A, B, and C, respectively. Task A takes a source video $V_\mathrm{src} \in \mathbb{R}^{F\times C\times H\times W}$ and a textual instruction $y$. Task B additionally takes one background image, while Task C takes one to three edited frames. We denote these reference images as $\{I_i \in \mathbb{R}^{1 \times C \times H \times W}\}_{i=1}^{N}$, where $N=1$ for Task B and $1\leq N\leq 3$ for Task C.

\subsection{Preliminary}
Our method is built on a large-scale pre-trained text-to-video latent diffusion model~\cite{wan2025wan} trained with rectified flow. A video $V_0$ is first encoded into a latent $z_0$ by a video variational autoencoder (VAE)~\cite{kingma2013auto}. Rectified flow defines a linear forward process, $z_t = (1-t)z_0 + t\epsilon$, which interpolates between the data latent $z_0$ and Gaussian noise $\epsilon$ at timestep $t\in[0,1]$. A video Diffusion Transformer (DiT) $v_\theta$ is trained to predict the velocity $\mathrm{d}z_t/\mathrm{d}t = \epsilon - z_0$ by minimizing the conditional flow matching (CFM) objective~\cite{lipman2022flow} below, and samples are generated by integrating the learned velocity field from noise back to data:
\begin{equation}
\label{eq:cfm}
\mathcal{L}_\text{CFM}(\theta) = \mathbb{E}_{t,z_0,\epsilon}\left\|v_{\theta}(z_t,t) - (\epsilon - z_0)\right\|^2_2.
\end{equation}

\subsection{MLLM Integration}
\label{sec:method_mllm}
To understand the multi-modal inputs of the three tasks, we integrate a Multi-modal Large Language Model (MLLM), which takes the source video, the reference images, and the textual instruction as input and provides rich semantic features for the video DiT.

Inspired by the MetaQuery structure~\cite{pan2025transfer}, we employ learnable queries that interact with the MLLM layers to aggregate the most relevant visual-textual information, followed by a simple two-layer MLP connector that bridges the MLLM and the DiT. We further add LoRA layers to the MLLM to adapt it to our background replacement task. To establish an initial alignment between the MLLM and the video DiT, we jointly pre-train the LoRA layers, the learnable queries, and the connector with a multi-task strategy comprising four tasks: text-to-video (T2V) generation, text-to-image (T2I) generation, video reconstruction, and image reconstruction. Specifically, we adopt the VidGen-1M~\cite{tan2024vidgen} and UltraVideo~\cite{xue2025ultravideo} datasets for T2V generation, and the MONET~\cite{aubin2026monet} and Fine-T2I~\cite{ma2026finet2i} datasets for T2I generation. The reconstruction tasks reuse the same video and image datasets, respectively, but feed the visual inputs directly into the MLLM to guide the video DiT to reconstruct them. Then, we adopt vision-based knowledge distillation (KD)~\cite{wang2025scaling} to further train these modules by distilling from the original text encoder, umT5~\cite{chung2023unimax}, using text prompts from several representative T2V datasets~\cite{tan2024vidgen,wang2026videoufo,umimarch_openvideo,goyal2017something,carreira2019short}. The details of vision-based knowledge distillation are provided in App.~\ref{sec:suppl_kd}. Both multi-task pre-training and distillation benefit the MLLM--DiT alignment, which is verified in the ablation studies (Sec.~\ref{sec:expr_ablation}).

\subsection{Video Background Replacement}
\label{sec:method_bg}
After the alignment stage, we train the model on our three video background replacement tasks. In this stage, we continue to update the learnable queries, the LoRA layers, and the connector, and additionally train the self-attention layers of the video DiT together with the two embeddings introduced below; all other parameters remain frozen. To guide the generation of the target video $V_\mathrm{tgt}$ with the source video $V_\mathrm{src}$, the textual instruction $y$, and the reference images $\{I_i\}$, we employ an in-context learning mechanism, which has proven effective in various video editing tasks~\cite{bai2025recammaster, xu2026mocha, li2025vfxmaster}. Specifically, we first encode the videos and images with the video VAE $\mathcal{E}$ of the video DiT, which yields the latents $z_\mathrm{tgt} = \mathcal{E}(V_\mathrm{tgt})$, $z_\mathrm{src} = \mathcal{E}(V_\mathrm{src})$, and $z_{I_i} = \mathcal{E}(I_i)$. These latents are concatenated along the frame dimension~\cite{bai2025recammaster} to form a unified latent $z = [z_{I_1},\dots,z_{I_N}, z_\mathrm{src}, z_\mathrm{tgt}] \in \mathbb{R}^{(2f + N)\times c\times h\times w}$ with $0\leq N\leq 3$, where only the target part $z_\mathrm{tgt}$ is noised during training. The unified latent $z$ is then patchified into visual tokens $x \in \mathbb{R}^{L \times D}$, where $L$ is the token length and $D$ is the hidden dimension of the video DiT. We apply 3D Rotary Positional Embeddings (RoPE)~\cite{su2024roformer} to each input component. The source video tokens $x_\mathrm{src}$ and the target video tokens $x_\mathrm{tgt}$ share the same frame indices, ranging from $0$ to $f-1$, as they have a frame-to-frame correspondence. A reference image $I_i$ at frame $F_i \in \{0,\dots,F-1\}$ of the target video is assigned the frame index $f_i = \lceil F_i/4 \rceil$ of the latent frame that contains it.

Task B and C both take reference images as input, but these images play different roles, serving as background images and reference frames, respectively. To inform the model of the role of each reference image, we propose a learnable reference type embedding $E_r \in \mathbb{R}^{2 \times D}$, with one entry for each of the two roles. Moreover, to achieve precise temporal control, we propose a learnable subframe anchor embedding $E_s \in \mathbb{R}^{5 \times D}$ that encodes the exact frame index of each reference image. The video VAE keeps the first frame uncompressed and compresses every four subsequent frames into a single latent frame, so the RoPE frame index alone cannot tell which of the four frames a reference image corresponds to. Therefore, $E_s$ consists of one entry for the first frame and four entries for the subframe positions within each compressed frame group. Both $E_r$ and $E_s$ are added to the reference image tokens. Finally, to improve inference efficiency, we train a variant of our model with Video Sparse Attention (VSA)~\cite{zhang2025vsa} and then apply phased distribution-matching distillation~\cite{yin2024improved} following LightX2V~\cite{lightx2v} for few-step inference. This yields two model variants: \textbf{MoBack-Base} and the accelerated \textbf{MoBack-Turbo}.

%% file: sec/4_data.tex
\section{Data}
\label{sec:data}

\begin{figure}[t]
  \centering
  \includegraphics[width=0.92\linewidth]{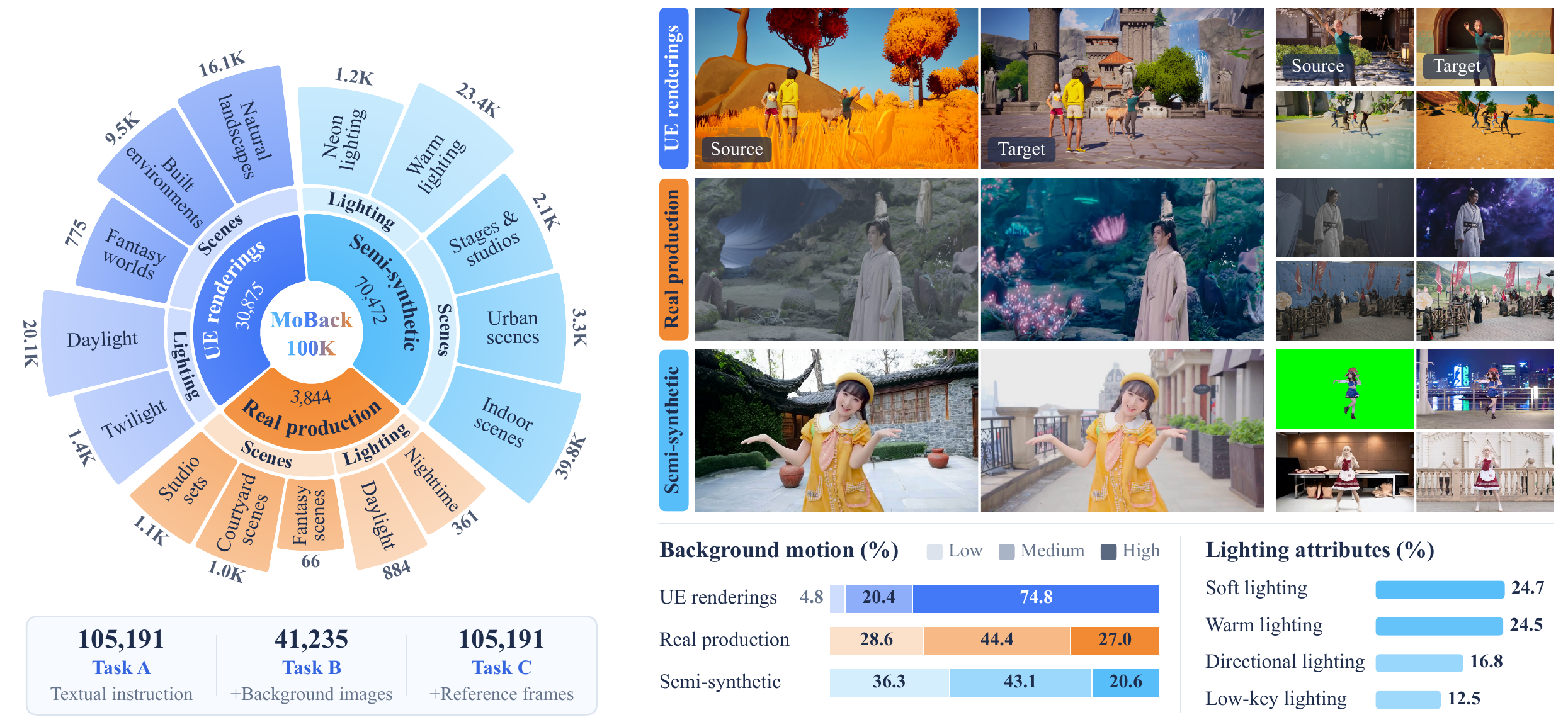}
  \caption{\textbf{Overview of MoBack-100K.} Left: statistics on data sources, scene and lighting coverage, and task counts, where arc angles and petal lengths are log-scaled by the number of pairs. Right: representative source--target pairs (source on the left, target on the right in each pair), background motion distributions, and the percentage of target videos exhibiting each lighting attribute.}
  \label{fig:data_stats}
\end{figure}

We construct \textbf{MoBack-100K}, a video background replacement dataset containing 105,191 source--target pairs of 49-frame videos from three complementary sources as described below. All pairs support Task A and C, and 41,235 pairs additionally support Task B. Fig.~\ref{fig:data_stats} summarizes the composition and coverage of MoBack-100K.

\subsection{Paired Video Construction}
\label{sec:data_pairs}

\paragraph{Rendered pairs.}
We use Unreal Engine (UE)~\cite{epicgames_unrealengine} to render paired videos with the same foreground motion in different background environments, which provides controlled scene changes and exact temporal correspondence. All rendered pairs are used for Task A and C, while 9,912 of them additionally include background-only renderings, which provide background images for Task B.

\paragraph{Real production pairs.}
We collect green- and blue-screen shots with their corresponding finished shots from public web sources, and use both editing directions as training pairs. We retrieve candidate finished shots via video retrieval and establish temporal correspondence through foreground feature matching, followed by SIFT~\cite{lowe2004distinctive} matching and RANSAC-based spatial alignment~\cite{fischler1981random}. The final video pairs incorporate foreground lighting adjustments that are consistent with the composited backgrounds.

\paragraph{Semi-synthetic pairs.}
We construct pairs from publicly available film clips and human-motion videos. For each original video, we synthesize a counterpart with a new background and use it as the source video, while the original video serves as the target. The synthesis mainly follows two complementary pipelines. The first \emph{MKL pipeline} extracts the original foreground with VideoMaMa~\cite{lim2026videomama} and generates an initial background replacement with Lumen~\cite{zeng2025lumen}. Since this replacement may alter the foreground, we recolor the extracted foreground to match the Lumen result using Monge--Kantorovich linear (MKL) color transfer~\cite{pitie2007linear} and composite it onto the generated scene, which preserves the subject's identity, details, and motion.
The second \emph{FlowPortal pipeline} uses Gemini 3.1 Flash Image~\cite{gemini31flashimage2026} to replace the background of the first frame and adapt the foreground appearance to the new environment while preserving its structure and identity. We then use FlowPortal~\cite{gao2026flowportal} to propagate the first-frame edit through the video while retaining the original subject and motion. We filter the synthesized videos from both pipelines based on motion consistency, foreground identity, boundary quality, and lighting compatibility. The detailed filtering procedure is provided in App.~\ref{sec:suppl_filtering}.

\subsection{Condition Construction and Annotation}
\label{sec:data_conditions}

\paragraph{Reference image construction.}
For background images conditioned replacement (Task B), each pair is assigned one background image together with its frame index. For UE pairs, we use the first frame of the target background-only rendering. For real production and semi-synthetic pairs, we remove the foreground subjects from a selected target frame using FLUX.2 Klein 9B~\cite{bfl2026flux2klein}, generate multiple candidates with different random seeds, and select the best one using Gemini 3.8 Flash~\cite{google2026gemini38}. For reference frames guided replacement (Task C), we select one to three complete target frames as reference frames.

\paragraph{Instruction annotation.}
We use Gemini 3.8 Flash~\cite{google2026gemini38} to inspect each source--target pair and annotate the background changes. Task A instructions describe the target background and its temporal changes, while Task B and C instructions complement the background image or reference frames with information such as motion, newly added content, and foreground relighting.

\subsection{Evaluation Benchmark}
\label{sec:data_benchmark}

We construct \textbf{MoBack-Bench} to evaluate background replacement under all three conditioning settings. It contains 150 source--target pairs of 49-frame videos, with 50 pairs from each data source: UE renderings, real production shots, and semi-synthetic videos. MoBack-Bench is held out from MoBack-100K and shares no video pairs with it. These pairs are selected for diversity in scene types, subject actions, camera motion as well as lighting changes, and include challenging cases such as occlusion, shadows, and foreground--background interaction. Task A and C are evaluated on all 150 pairs, while Task B is evaluated on the 50 UE pairs, which provide background-only renderings.

%% file: sec/5_expr.tex
\section{Experiments}
\label{sec:expr}

We evaluate MoBack-Base and MoBack-Turbo on Task A, B, and C using MoBack-Bench (Sec.~\ref{sec:data_benchmark}), and additionally on Task A using the 59 background change cases of OpenVE-Bench~\cite{he2025openve}.

\subsection{Experimental Setup}
\label{sec:expr_setup}

\paragraph{Implementation details.}
MoBack is built on Wan2.2-T2V-A14B~\cite{wan2025wan} and uses Qwen3-VL-8B~\cite{bai2025qwen3} as the MLLM. The first stage trains only the learnable queries, LoRA parameters, and connector to align the MLLM with the frozen DiT. The second stage additionally trains the DiT self-attention layers and the two learnable reference embeddings. We evaluate our MoBack at 720p resolution with 49 frames on MoBack-Bench and up to 81 frames on OpenVE-Bench. MoBack-Base uses 20 denoising steps and MoBack-Turbo uses four steps. Further training details are provided in App.~\ref{sec:suppl_method}.

\paragraph{Compared methods.}
We quantitatively compare against seven recent and representative methods for video background replacement: Sparkle~\cite{zeng2026sparkle}, FlowPortal~\cite{gao2026flowportal}, ID-V2V~\cite{xu2026id}, MiniMax-H3~\cite{minimax2026h3}, Kiwi-Edit~\cite{lin2026kiwi}, Editto (Ditto)~\cite{bai2026scaling}, and Bernini~\cite{liu2026bernini}. We evaluate Sparkle and Editto on Task A, ID-V2V on Task C, MiniMax-H3 and Bernini on Task A/B/C, and the remaining methods on Task A/B. We additionally include Wan 3.0~\cite{alibaba2026wan3} in the qualitative comparisons.

\paragraph{Evaluation metrics.}
On MoBack-Bench, we use Gemini 3.8 Flash~\cite{google2026gemini38} to rate each edited video with five perceptual scores (1--5): condition adherence (CA), foreground preservation (FP), foreground--background harmony (FH), visual quality (VQ), and temporal consistency and motion preservation (TM). To evaluate source preservation, we additionally report DINO-P, the cosine similarity of DINOv2~\cite{oquab2023dinov2} patch features between the source and edited videos within the source-person region, and PCK, the percentage of CoTracker3~\cite{karaev2024cotracker3} points on the source person whose motion in the edited video stays within 2\% of the frame diagonal of their source motion. We also report the average scores of PSNR, SSIM as well as LPIPS~\cite{zhang2018perceptual} between corresponding frames of the edited and ground-truth videos on Task B and C to assess target fidelity. On OpenVE-Bench~\cite{he2025openve}, we follow the original evaluation scores, including instruction compliance (Ins), consistency and detail fidelity (Cons), and visual quality and stability (VQ), each scored from 1 to 5, and Overall, which is their mean, except that we replace Gemini 2.5 Pro used in OpenVE with Gemini 3.8 Flash as the evaluator.

\begin{table}[!htb]
  \centering
  \captionsetup{skip=3pt}
  \caption{\textbf{Quantitative comparisons on MoBack-Bench.} CA, FP, FH, VQ, and TM are Gemini 3.8 Flash perceptual scores (1--5). DINO-P and PCK assess source-person appearance and motion preservation. PCK is reported as a percentage at a 2\% diagonal threshold. PSNR (dB), SSIM, and LPIPS measure target fidelity. Time is the average inference time (s) per 49-frame 720p video on an NVIDIA H200 GPU. ``---'' denotes not applicable.}
  \label{tab:moback_bench}
  \scriptsize
  \renewcommand{\arraystretch}{0.98}
  \setlength{\aboverulesep}{1pt}
  \setlength{\belowrulesep}{1pt}
  \setlength{\tabcolsep}{2.5pt}
  \begin{tabularx}{\textwidth}{l*{5}{Y}cc*{3}{Y}c}
      \toprule[1.2pt]
      \multirow{2}{*}[-0.5ex]{Method} & \multicolumn{5}{c}{MLLM perceptual scores} & \multicolumn{2}{c}{Source preservation} & \multicolumn{3}{c}{Target fidelity} & \multirow{2}{*}[-0.5ex]{Time/s$\downarrow$} \\
      \cmidrule[0.5pt](lr){2-6} \cmidrule[0.5pt](lr){7-8} \cmidrule[0.5pt](lr){9-11}
       & CA$\uparrow$ & FP$\uparrow$ & FH$\uparrow$ & VQ$\uparrow$ & TM$\uparrow$ & DINO-P$\uparrow$ & PCK$\uparrow$ & PSNR$\uparrow$ & SSIM$\uparrow$ & LPIPS$\downarrow$ & \\
      \midrule[0.6pt]
      \rowcolor{tablegroup}\multicolumn{12}{c}{\textit{Task A: Textual instruction guided background replacement}} \\
      \midrule[0.4pt]
      Sparkle~\cite{zeng2026sparkle} & 3.43 & 3.06 & 3.08 & 2.98 & 2.99 & 0.7703 & 86.66 & --- & --- & --- & \underline{41.69} \\
      FlowPortal~\cite{gao2026flowportal} & 2.51 & 2.29 & 2.53 & 2.71 & 2.37 & 0.5091 & 67.94 & --- & --- & --- & 142.28 \\
      MiniMax-H3~\cite{minimax2026h3} & 3.68 & 3.55 & \underline{3.57} & \underline{3.67} & 3.22 & 0.6159 & 65.86 & --- & --- & --- & 568.84 \\
      Kiwi-Edit~\cite{lin2026kiwi} & 3.15 & 3.08 & 3.00 & 2.85 & 3.16 & 0.7718 & 90.37 & --- & --- & --- & \textbf{40.82} \\
      Editto (Ditto)~\cite{bai2026scaling} & 2.89 & 2.69 & 2.79 & 2.80 & 2.96 & 0.6322 & 81.84 & --- & --- & --- & 703.26 \\
      Bernini~\cite{liu2026bernini} & \textbf{3.91} & 3.67 & 3.42 & 3.50 & 3.83 & 0.8120 & 92.21 & --- & --- & --- & 2280.10 \\
      \rowcolor{tableours}\textbf{MoBack-Base (Ours)} & \underline{3.78} & \underline{3.82} & 3.45 & 3.63 & \underline{3.91} & \underline{0.8598} & \underline{94.28} & --- & --- & --- & 642.00 \\
      \rowcolor{tableours}\textbf{MoBack-Turbo (Ours)} & \underline{3.78} & \textbf{3.94} & \textbf{3.65} & \textbf{3.77} & \textbf{3.95} & \textbf{0.8822} & \textbf{95.69} & --- & --- & --- & 45.67 \\
      \midrule[0.6pt]
      \rowcolor{tablegroup}\multicolumn{12}{c}{\textit{Task B: Background images conditioned background replacement}} \\
      \midrule[0.4pt]
      FlowPortal~\cite{gao2026flowportal} & 2.44 & 2.20 & 2.24 & 2.46 & 2.24 & 0.3813 & 52.92 & 15.23 & 0.4548 & 0.4288 & 141.28 \\
      MiniMax-H3~\cite{minimax2026h3} & 2.96 & 3.20 & 3.10 & 3.30 & 2.84 & 0.5750 & 65.04 & 14.24 & 0.3961 & 0.5255 & 686.80 \\
      Kiwi-Edit~\cite{lin2026kiwi} & 2.48 & 2.86 & 2.66 & 2.64 & 3.00 & 0.7230 & 86.97 & 11.58 & 0.3272 & 0.7080 & \textbf{48.32} \\
      Bernini~\cite{liu2026bernini} & 3.44 & 2.66 & 2.96 & 2.94 & 3.08 & 0.6583 & 82.15 & 17.33 & 0.4616 & 0.2821 & 3768.32 \\
      \rowcolor{tableours}\textbf{MoBack-Base (Ours)} & \underline{3.82} & \underline{3.72} & \underline{3.32} & \underline{3.68} & \underline{3.84} & \underline{0.8068} & \textbf{93.50} & \underline{23.73} & \textbf{0.7829} & \underline{0.1287} & 659.85 \\
      \rowcolor{tableours}\textbf{MoBack-Turbo (Ours)} & \textbf{3.84} & \textbf{3.84} & \textbf{3.52} & \textbf{3.86} & \textbf{3.86} & \textbf{0.8120} & \underline{93.12} & \textbf{23.76} & \underline{0.7790} & \textbf{0.1237} & \underline{48.34} \\
      \midrule[0.6pt]
      \rowcolor{tablegroup}\multicolumn{12}{c}{\textit{Task C: Reference frames guided background replacement}} \\
      \midrule[0.4pt]
      MiniMax-H3~\cite{minimax2026h3} & 3.52 & 3.43 & 3.42 & 3.36 & 3.29 & 0.7456 & 79.99 & 19.98 & 0.6056 & 0.2675 & 678.64 \\
      ID-V2V~\cite{xu2026id} & 3.85 & \underline{3.82} & 3.65 & 3.69 & 3.72 & 0.8592 & 92.35 & 21.09 & 0.6785 & 0.2135 & 428.14 \\
      Bernini~\cite{liu2026bernini} & 3.83 & 3.57 & 3.61 & 3.51 & 3.67 & 0.7962 & 82.78 & 21.71 & 0.6734 & 0.1854 & 3789.84 \\
      \rowcolor{tableours}\textbf{MoBack-Base (Ours)} & \textbf{3.94} & \textbf{3.93} & \underline{3.79} & \underline{3.80} & \textbf{3.93} & \textbf{0.8655} & \underline{94.52} & \underline{27.87} & \underline{0.8613} & \underline{0.0920} & \underline{340.71} \\
      \rowcolor{tableours}\textbf{MoBack-Turbo (Ours)} & \underline{3.91} & \textbf{3.93} & \textbf{3.81} & \textbf{3.83} & \underline{3.91} & \underline{0.8652} & \textbf{94.83} & \textbf{27.92} & \textbf{0.8641} & \textbf{0.0917} & \textbf{48.39} \\
      \bottomrule[1.2pt]
  \end{tabularx}
\end{table}
\FloatBarrier

\subsection{Quantitative Comparisons}
\label{sec:expr_quantitative}

\paragraph{Comparison on MoBack-Bench.}
As shown in Table~\ref{tab:moback_bench}, our MoBack achieves the best results on all metrics except CA on Task A, and on all metrics on Task B and C, with substantial gains in target fidelity (PSNR +6.4\,dB on Task B and +6.2\,dB on Task C over the strongest baseline). With only four denoising steps, MoBack-Turbo matches or even surpasses MoBack-Base across all three tasks. It is also efficient, taking only 46--48\,s per video, which is 7--14$\times$ faster than MoBack-Base and on par with the fastest baselines. We attribute this to its distribution-matching distillation, which does not bound the student by its teacher's sampling trajectories (see App.~\ref{sec:suppl_turbo_analysis}).

\paragraph{Comparison on OpenVE-Bench background change.}
As shown in Table~\ref{tab:openve_background}, MoBack-Base and MoBack-Turbo achieve the highest Cons (3.78) and VQ/Overall scores (3.78 and 3.84), respectively, outperforming all baselines overall (3.81 and 3.84 vs.\ 3.80 for Bernini).

\begin{table}[!ht]
  \centering
  \captionsetup{skip=3pt}
  \caption{\textbf{Background replacement on OpenVE-Bench (59 samples).} Ins, Cons, and VQ are scored from 1 to 5, and Overall is their mean.}
  \label{tab:openve_background}
  \footnotesize
  \renewcommand{\arraystretch}{1.0}
  \setlength{\aboverulesep}{1.2pt}
  \setlength{\belowrulesep}{1.2pt}
  \setlength{\tabcolsep}{6pt}
  \begin{tabularx}{0.76\textwidth}{l*{4}{Y}}
      \toprule[1.2pt]
      Method & Ins$\uparrow$ & Cons$\uparrow$ & VQ$\uparrow$ & Overall$\uparrow$ \\
      \midrule[0.6pt]
      Sparkle~\cite{zeng2026sparkle} & 3.61 & 3.29 & 3.31 & 3.40 \\
      FlowPortal~\cite{gao2026flowportal} & 1.92 & 1.86 & 1.86 & 1.88 \\
      MiniMax-H3~\cite{minimax2026h3} & 3.63 & 3.39 & 3.41 & 3.47 \\
      Kiwi-Edit~\cite{lin2026kiwi} & 3.22 & 3.10 & 3.10 & 3.14 \\
      Editto (Ditto)~\cite{bai2026scaling} & 1.66 & 1.63 & 1.63 & 1.64 \\
      Bernini~\cite{liu2026bernini} & \textbf{4.08} & 3.68 & 3.64 & 3.80 \\
      \midrule[0.4pt]
      \rowcolor{tableours}\textbf{MoBack-Base (Ours)} & 3.90 & \textbf{3.78} & \underline{3.75} & \underline{3.81} \\
      \rowcolor{tableours}\textbf{MoBack-Turbo (Ours)} & \underline{3.97} & \underline{3.76} & \textbf{3.78} & \textbf{3.84} \\
      \bottomrule[1.2pt]
  \end{tabularx}
\end{table}

\subsection{Qualitative Comparisons}
\label{sec:expr_qualitative}

\begin{figure}[!ht]
  \centering
  \includegraphics[width=\linewidth]{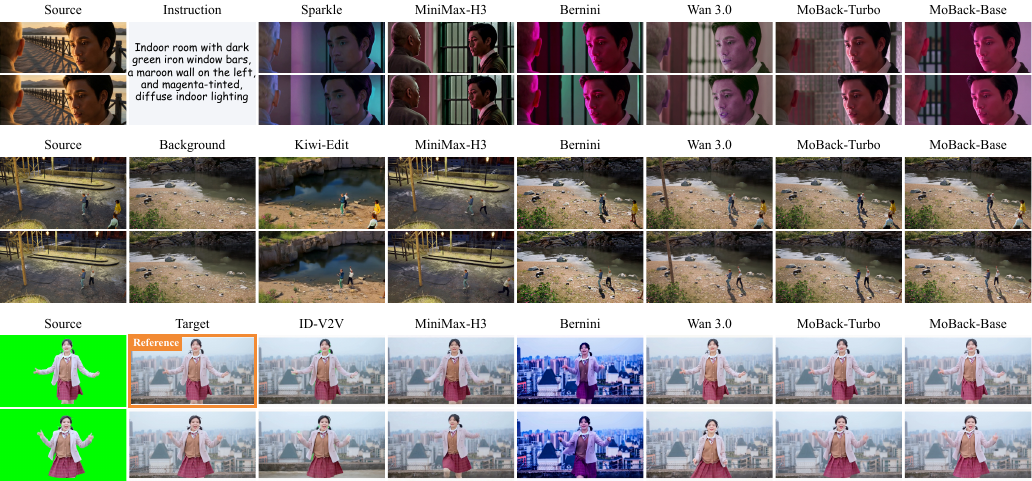}
  \caption{\textbf{Qualitative comparisons on MoBack-Bench} for Task A (top), Task B (middle), and Task C (bottom). From left to right, each column shows the source video, the condition, or a method's output, and each row shows one frame. In Task C, frame 6 (marked) of the ground-truth video serves as the reference frame. The second row (frame 46) shows how the appearance of the reference frame propagates. More baselines and video results are provided in App.~\ref{sec:suppl_qualitative} and on our project page.}
  \label{fig:qualitative}
\end{figure}

\begin{figure}[!ht]
  \centering
  \includegraphics[width=0.78\linewidth]{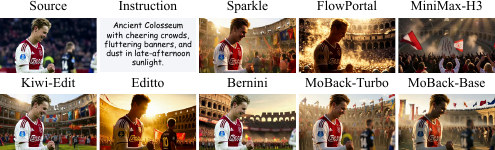}
  \caption{\textbf{Qualitative comparison on OpenVE-Bench.} MiniMax-H3 removes the player, FlowPortal darkens him, and Editto alters his jersey, whereas our MoBack preserves and relights the foreground.}
  \label{fig:openve_qual}
\end{figure}

Fig.~\ref{fig:qualitative} compares results on all three tasks. In Task A, Sparkle does not produce the requested window bars. MiniMax-H3 reframes the shot and changes the subjects' scale and position, and Wan 3.0 alters the subject's face. In Task B, Kiwi-Edit synthesizes a different scene instead of the given background. MiniMax-H3 keeps the source background, and Wan 3.0 leaves a pillar from the source scene. In Task C, MiniMax-H3 follows the reference background but changes the dancer's arm motion at frame 46. Bernini already deviates from the reference at frame 6, shifting the color tone and the dance motion. In contrast, our MoBack matches the reference at frame 6 and propagates it to frame 46. Our MoBack follows the given conditions while preserving the foreground identity and motion in all three tasks. On OpenVE-Bench (Fig.~\ref{fig:openve_qual}), our MoBack likewise preserves and relights the foreground, whereas the compared methods remove, darken, or alter the subject.

\FloatBarrier

\subsection{Ablation Studies and Analysis}
\label{sec:expr_ablation}

\begin{figure}[!ht]
  \centering
  \includegraphics[width=0.80\linewidth]{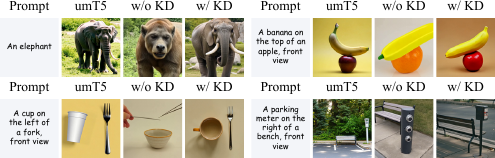}
  \caption{\textbf{Qualitative text-to-video results} before background replacement training. ``w/o KD'' and ``w/ KD'' denote the MLLM alignment without and with KD.}
  \label{fig:t2v_qual}
\end{figure}

\paragraph{Text-to-video generation.}
Before training for background replacement, we first evaluate the text-to-video generative ability of the video DiT and our integrated MLLM on the 16-dimension VBench suite~\cite{huang2024vbench}. As shown in Table~\ref{tab:t2v_alignment_main}, compared with multi-task pre-training alone, KD improves the semantic score by 11.55 points and the total score by 3.50 points, reaching a total score of 82.61 that is comparable to native umT5 (82.30). Multi-task pre-training alone often generates wrong objects or attributes, while KD further corrects them as shown in Fig.~\ref{fig:t2v_qual}.

\begin{table}[!ht]
  \centering
  \caption{\textbf{Text-to-video generation on VBench~\cite{huang2024vbench}} before background replacement training.}
  \label{tab:t2v_alignment_main}
  \small
  \renewcommand{\arraystretch}{1.12}
  \setlength{\tabcolsep}{6pt}
  \begin{tabularx}{0.72\textwidth}{l*{3}{Y}}
      \toprule[1.2pt]
      Variant & Quality$\uparrow$ & Semantic$\uparrow$ & Total$\uparrow$ \\
      \midrule[0.6pt]
      Native umT5 & \underline{83.73} & \textbf{76.56} & \underline{82.30} \\
      \midrule[0.4pt]
      MLLM + Multi-task & 83.63 & 61.03 & 79.11 \\
      \rowcolor{tableours}\textbf{MLLM + Multi-task + KD} & \textbf{85.12} & \underline{72.58} & \textbf{82.61} \\
      \bottomrule[1.2pt]
  \end{tabularx}
\end{table}

\begin{figure}[!ht]
  \centering
  \includegraphics[width=0.84\linewidth]{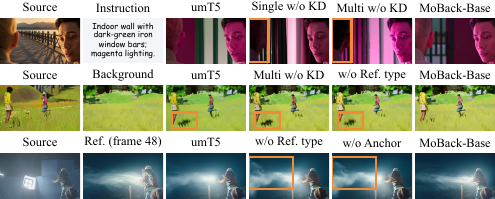}
  \caption{\textbf{Qualitative ablations on MoBack-Bench.} ``umT5'' uses the original umT5 text encoder. ``Single'' and ``Multi'' denote single-task and multi-task pre-training, respectively. ``Ref. type'' and ``Anchor'' denote reference type embedding and subframe anchor embedding, respectively. The orange boxes mark failure regions.}
  \label{fig:ablation_qual}
\end{figure}

\paragraph{Multi-task pre-training and KD.}
We compare single-task pre-training, which uses T2V data only, and multi-task pre-training without KD (Sec.~\ref{sec:method_mllm}) against MoBack-Base, which uses multi-task pre-training with KD on our video background replacement task. As reported in Table~\ref{tab:ablation}, multi-task pre-training markedly improves condition adherence on Task A (CA 3.34 vs.\ 3.77), and KD further improves target fidelity, raising PSNR by 0.90\,dB on Task B and 1.40\,dB on Task C, as well as temporal consistency across all three tasks (TM 3.83 vs.\ 3.91, 3.78 vs.\ 3.84, and 3.85 vs.\ 3.93). Using the original umT5 text encoder consistently degrades perceptual quality, source preservation, and target fidelity across all three tasks as shown in Fig.~\ref{fig:ablation_qual}.

\paragraph{DiT learnable embeddings.}
We separately disable the reference type embedding (Task B and C) and the subframe anchor embedding (Task C) during training and retrain the model to analyze their importance. As reported in Table~\ref{tab:ablation}, removing either embedding lowers target fidelity, reducing PSNR by 0.62\,dB on Task B and 1.42\,dB on Task C. What's more, the DiT model cannot fully preserve the details in the reference images without the help of these two learnable embeddings, as shown in Fig.~\ref{fig:ablation_qual}.

\begin{table}[!ht]
  \centering
  \captionsetup{skip=3pt}
  \caption{\textbf{Ablations on MoBack-Bench}, grouped by different tasks. All the metrics follow Table~\ref{tab:moback_bench}.}
  \label{tab:ablation}
  \footnotesize
  \renewcommand{\arraystretch}{1.02}
  \setlength{\aboverulesep}{1.2pt}
  \setlength{\belowrulesep}{1.2pt}
  \setlength{\tabcolsep}{2.5pt}
  \begin{tabularx}{\textwidth}{l*{5}{Y}cc*{3}{Y}}
      \toprule[1.2pt]
      \multirow{2}{*}[-0.5ex]{Variant} & \multicolumn{5}{c}{MLLM perceptual scores} & \multicolumn{2}{c}{Source preservation} & \multicolumn{3}{c}{Target fidelity} \\
      \cmidrule[0.5pt](lr){2-6} \cmidrule[0.5pt](lr){7-8} \cmidrule[0.5pt](lr){9-11}
       & CA$\uparrow$ & FP$\uparrow$ & FH$\uparrow$ & VQ$\uparrow$ & TM$\uparrow$ & DINO-P$\uparrow$ & PCK$\uparrow$ & PSNR$\uparrow$ & SSIM$\uparrow$ & LPIPS$\downarrow$ \\
      \midrule[0.6pt]
      \rowcolor{tablegroup}\multicolumn{11}{c}{\textit{Task A: Textual instruction guided background replacement}} \\
      \midrule[0.4pt]
      umT5 & 3.41 & 3.53 & 3.11 & 3.31 & 3.65 & 0.8468 & 93.69 & --- & --- & --- \\
      Single-task, w/o KD & 3.34 & 3.69 & 3.19 & 3.28 & 3.72 & 0.8503 & 92.84 & --- & --- & --- \\
      Multi-task, w/o KD & \underline{3.77} & \underline{3.75} & \underline{3.43} & \underline{3.58} & \underline{3.83} & \underline{0.8522} & \textbf{94.44} & --- & --- & --- \\
      \rowcolor{tableours}\textbf{MoBack-Base} & \textbf{3.78} & \textbf{3.82} & \textbf{3.45} & \textbf{3.63} & \textbf{3.91} & \textbf{0.8598} & \underline{94.28} & --- & --- & --- \\
      \midrule[0.6pt]
      \rowcolor{tablegroup}\multicolumn{11}{c}{\textit{Task B: Background images conditioned background replacement}} \\
      \midrule[0.4pt]
      umT5 & 3.62 & 3.54 & 3.14 & 3.66 & 3.58 & 0.7854 & 91.32 & 22.40 & 0.7634 & 0.1701 \\
      Single-task, w/o KD & 3.76 & 3.64 & 3.26 & 3.64 & 3.68 & 0.7974 & 92.49 & 22.57 & 0.7606 & 0.1408 \\
      Multi-task, w/o KD & 3.80 & 3.66 & 3.30 & \underline{3.66} & 3.78 & 0.8040 & 91.79 & 22.83 & 0.7662 & 0.1527 \\
      w/o Reference type & \textbf{3.82} & \underline{3.70} & \textbf{3.32} & \underline{3.66} & \underline{3.80} & \underline{0.8047} & \underline{93.47} & \underline{23.11} & \underline{0.7733} & \underline{0.1315} \\
      \rowcolor{tableours}\textbf{MoBack-Base} & \textbf{3.82} & \textbf{3.72} & \textbf{3.32} & \textbf{3.68} & \textbf{3.84} & \textbf{0.8068} & \textbf{93.50} & \textbf{23.73} & \textbf{0.7829} & \textbf{0.1287} \\
      \midrule[0.6pt]
      \rowcolor{tablegroup}\multicolumn{11}{c}{\textit{Task C: Reference frames guided background replacement}} \\
      \midrule[0.4pt]
      umT5 & 3.83 & 3.81 & 3.61 & 3.65 & 3.77 & 0.8598 & 94.18 & \underline{27.12} & \underline{0.8514} & \underline{0.1037} \\
      Single-task, w/o KD & \underline{3.93} & 3.87 & 3.71 & 3.60 & 3.84 & 0.8632 & 94.31 & 26.54 & 0.8419 & 0.1151 \\
      Multi-task, w/o KD & 3.91 & \underline{3.92} & \underline{3.79} & \textbf{3.85} & 3.85 & 0.8641 & 94.38 & 26.47 & 0.8333 & 0.1059 \\
      w/o Reference type & 3.89 & 3.91 & 3.77 & \underline{3.84} & \underline{3.89} & \underline{0.8651} & \textbf{94.58} & 26.45 & 0.8329 & 0.1046 \\
      w/o Subframe anchor & 3.89 & 3.91 & \textbf{3.80} & \underline{3.84} & \underline{3.89} & 0.8649 & 94.46 & 26.45 & 0.8328 & 0.1044 \\
      \rowcolor{tableours}\textbf{MoBack-Base} & \textbf{3.94} & \textbf{3.93} & \underline{3.79} & 3.80 & \textbf{3.93} & \textbf{0.8655} & \underline{94.52} & \textbf{27.87} & \textbf{0.8613} & \textbf{0.0920} \\
      \bottomrule[1.2pt]
  \end{tabularx}
\end{table}
\FloatBarrier

%% file: sec/6_conclusion.tex
\section{Conclusion}
\label{sec:conclusion}

In this paper, we present MoBack, an end-to-end video background replacement model that accepts versatile guidance, including textual instructions, background images, and reference frames while preserving the foreground performance. Specifically, MoBack leverages an MLLM to interpret the multi-modal inputs and guide the generation process of the video DiT, while incorporating reference type and subframe anchor embeddings to specify the role and frame index of each reference image. We further construct the MoBack-100K training dataset and MoBack-Bench evaluation benchmark. Extensive experiments demonstrate that our MoBack model outperforms existing methods in replacement quality, foreground preservation as well as controllability, and MoBack-Turbo retains this quality with only four denoising steps. The MoBack-Turbo inference code is open source. Pretrained weights and ComfyUI workflows are available through \url{https://github.com/Orange-3DV-Team/MoBack}. We will release the cleared portions of MoBack-100K and MoBack-Bench after copyright and compliance review.

%% file: sec/limitations_supplement.tex
\section{Limitations}
\label{sec:suppl_limitations}

\begin{figure}[!htbp]
  \centering
  \includegraphics[width=0.78\linewidth]{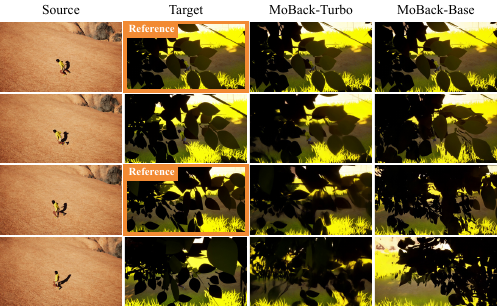}
  \caption{\textbf{Foliage occlusion in Task C.} Rows show frames 23, 32, 40, and 48 from top to bottom. Orange outlines mark the two target frames supplied as references.}
  \label{fig:suppl_foliage}
\end{figure}

MoBack can lose track of fine-grained occlusion ordering when a moving subject passes behind dense, semi-transparent foliage. In the Task C example in Fig.~\ref{fig:suppl_foliage}, both MoBack-Base and MoBack-Turbo closely match the leaves around the runner at the first reference (frame~23). By frame~40, however, the leaf shapes and their overlap with the runner drift from the second reference, and by frame~48 the runner becomes difficult to distinguish through the foliage gaps in either output. Because foreground occluders are absent from the source video and only observed in sparse target reference frames without explicit depth or matting supervision, propagating fine-scale layer ordering across unreferenced frames remains challenging.

\FloatBarrier

%% file: sec/method_supplement.tex
\section{Method and Training Details}
\label{sec:suppl_method}

Table~\ref{tab:suppl_training_stages} summarizes all training stages. Unless noted otherwise, all stages use AdamW, BF16 precision, and an EMA decay of $0.999$.

\begin{table}[!htbp]
  \centering
  \caption{\textbf{Summary of training stages.} ``Conditioner'' denotes the learnable queries, MLLM LoRA layers, and MLP connector.}
  \label{tab:suppl_training_stages}
  \scriptsize
  \setlength{\tabcolsep}{0pt}
  \begin{tabular*}{\textwidth}{@{\extracolsep{\fill}}lllrcc@{}}
    \toprule[1.5pt]
    Stage & Initialization & Trainable modules & Updates & LR & Global batch \\
    \midrule[1pt]
    Multi-task pre-training & Qwen3-VL-8B + Wan2.2 & Conditioner & 30,000 & $10^{-5}$/$10^{-4}$ & 64 (img)/8 (vid) \\
    Vision-based KD & Multi-task pre-train. & Conditioner & 9,000 & $10^{-5}$ & 8 \\
    Task A training & Vision-based KD & Conditioner + DiT self-attn + $E_r$, $E_s$ & 11,000 & $10^{-5}$ & 8 \\
    Joint A/B/C (MoBack-Base) & Task A training & Conditioner + DiT self-attn + $E_r$, $E_s$ & 15,000 & $10^{-5}$ & 8 \\
    VSA training & MoBack-Base & DiT self-attn + VSA gates & 4,000 & $10^{-6}$ & 8 \\
    Phased DMD (MoBack-Turbo) & VSA training & Four-step LoRA (rank 64) & 400 & $10^{-5}$ & 8 \\
    \bottomrule[1.5pt]
  \end{tabular*}
\end{table}

\subsection{MLLM Integration and Pre-training}
\label{sec:suppl_pretrain}

We use Qwen3-VL-8B-Instruct~\cite{bai2025qwen3} with a frozen vision tower and LoRA layers~\cite{hu2021lora} (rank $64$, $\alpha=128$) in the LLM. Following MetaQuery~\cite{pan2025transfer}, $256$ learnable queries (for images) or $512$ queries (for $13$ uniformly sampled video frames) pass through a two-layer MLP connector into the frozen DiT cross-attention layers.

During pre-training, the conditioner is trained on four tasks using the flow matching objective (Eq.~\eqref{eq:cfm}): T2V ($126,620$ pairs from VidGen-1M~\cite{tan2024vidgen} and UltraVideo~\cite{xue2025ultravideo}), T2I ($315,038$ images from MONET~\cite{aubin2026monet} and Fine-T2I~\cite{ma2026finet2i}), and image/video reconstruction on the same data, each sampled with probability $25\%$. Videos use $49$ frames at a pixel area of $262,144$, with condition dropout $0.1$ and learning rates $10^{-5}$ (LoRA) and $10^{-4}$ (queries and connector).

\subsection{Vision-based Knowledge Distillation}
\label{sec:suppl_kd}

To transfer native text-conditioning behavior to the MLLM branch~\cite{wang2025scaling}, we distill from the frozen umT5-conditioned Wan2.2-T2V-A14B~\cite{wan2025wan,chung2023unimax} teacher into our MLLM-conditioned student (updating only the conditioner). On each driving prompt, the student runs a $50$-step Euler trajectory with $\text{CFG}=6$ and caches six states at steps $\{0, 10, 20, 30, 40, 49\}$ without gradients. Prompts are paired into $(A, B)$, and at each cached state both models predict raw velocities under the empty condition $\varnothing$, prompt $A$, and prompt $B$:
\begin{equation}
\begin{aligned}
\mathcal{L}_{\mathrm{KD}} &= \frac{1}{3}\sum_{c\in\{\varnothing,A,B\}} \operatorname{mean}\left[\Delta_c^2\right],\\
\Delta_c &= v_S(z_t,t,c)-\operatorname{stopgrad}\left(v_T(z_t,t,c)\right).
\end{aligned}
\label{eq:suppl_kd}
\end{equation}
The empty condition trains the unconditional branch required by CFG, while supervising a second text on the same state isolates the effect of the text condition. Each trajectory supplies six consecutive updates before refreshing with the updated student. The first $6,000$ updates use $32,000$ text-only captions (filtered by quality and balanced across $512$ semantic clusters from VidGen-1M, OpenVideo~\cite{umimarch_openvideo}, VideoUFO~\cite{wang2026videoufo}, Kinetics-700~\cite{carreira2019short}, and Something-Something V2~\cite{goyal2017something}), followed by $3,000$ updates on $2,672$ composition-focused prompts.

\subsection{Background Replacement Training}
\label{sec:suppl_stage2}

Starting from the KD checkpoint, we first train on Task A and then jointly on Tasks A/B/C. The trainable modules are the conditioner, the self-attention layers of both Wan2.2 noise experts, and the zero-initialized reference type and subframe anchor embeddings $E_r, E_s$; all other weights remain frozen. Following Sec.~\ref{sec:method_bg}, only the noisy target segment is supervised, and the MLLM and the DiT in-context branch receive the same reference images and target frame indices. Task C samples $1$, $2$, or $3$ reference frames with probabilities $50\%$, $25\%$, and $25\%$; we drop instructions with probability $0.1$ and Task B background references with probability $0.05$ to support CFG. Training runs on $49$-frame videos at a pixel area of $399,360$.

\subsection{MoBack-Turbo Acceleration}
\label{sec:suppl_turbo}

Initialized from MoBack-Base, we first train the DiT self-attention layers with Video Sparse Attention (VSA)~\cite{zhang2025vsa}, increasing sparsity from $0.70$ to $0.90$ by $0.02$ every $5$ updates ($\text{EMA decay}=0.99$). We then apply phased distribution-matching distillation~\cite{yin2024improved,lightx2v} using a rank-$64$ four-step LoRA initialized from the Wan2.2 Lightning LoRA~\cite{lightx2v}, distilling from MoBack-Base with CFG $5.0/1.5/1.0$ for Tasks A/B/C. The two noise experts are distilled separately, split at the native boundary $\sigma=0.875$, for $200$ student updates each ($5$ fake-score updates per student step, fake-score $\text{LR}=4\times 10^{-7}$, $\text{EMA decay}=0.99$), absorbing CFG into the student.

\subsection{Inference Settings}
\label{sec:suppl_inference}

Table~\ref{tab:suppl_inference} lists the inference configurations. MoBack-Bench evaluates $49$ frames at $720\text{p}$ (pixel area of about $921,600$ with the source aspect ratio preserved); OpenVE-Bench evaluates up to $81$ consecutive frames ($4k+1$) at $15\text{ FPS}$. Runtime is measured end-to-end on a single NVIDIA H200 GPU. Because MoBack-Base uses CFG $=1.0$ for Task C, it skips the unconditional forward pass and runs roughly twice as fast on Task C as on Tasks A and B (Table~\ref{tab:moback_bench}).

\begin{table}[!htbp]
  \centering
  \caption{\textbf{Inference settings of MoBack-Base and MoBack-Turbo.} The seed entry lists MoBack-Bench / OpenVE-Bench.}
  \label{tab:suppl_inference}
  \small
  \setlength{\tabcolsep}{14pt}
  \begin{tabular}{@{}lcc@{}}
    \toprule[1.5pt]
    Setting & MoBack-Base & MoBack-Turbo \\
    \midrule[1pt]
    Sampler & UniPC & LightX2V four-step \\
    Denoising steps & 20 & 4 \\
    Shift & 5.0 & 5.0 \\
    CFG (Task A / B / C) & 5.0 / 1.5 / 1.0 & 1.0 / 1.0 / 1.0 \\
    Seed & 42 / 0 & 42 / 0 \\
    \bottomrule[1.5pt]
  \end{tabular}
\end{table}
\FloatBarrier

%% file: sec/data_supplement.tex
\section{Data Construction Details}
\label{sec:suppl_data}

\subsection{Dataset Composition}

MoBack-100K contains 105,191 distinct directed source--target pairs before task expansion or repeated sampling. A directed pair specifies both the input video and its supervision target; reversing a pair creates another training example. Table~\ref{tab:suppl_data_sources} details the construction direction, task availability, and Task B background image source.

\begin{table}[!htbp]
  \centering
  \caption{\textbf{Detailed composition of MoBack-100K.} All pairs support Tasks A and C; Task B is available for the counts shown in the last column. Task C pairs use one to three complete target frames as reference frames.}
  \label{tab:suppl_data_sources}
  \small
  \setlength{\tabcolsep}{4pt}
  \begin{tabular}{@{}>{\raggedright\arraybackslash}p{0.20\textwidth}r>{\raggedright\arraybackslash}p{0.26\textwidth}l>{\raggedright\arraybackslash}p{0.27\textwidth}@{}}
    \toprule[1.5pt]
    Source & Pairs & Source $\rightarrow$ target & Tasks & Task B background image (pairs) \\
    \midrule[1pt]
    UE with background renders & 9,912 & Paired scene renderings & A/B/C & Clean background render (9,912) \\
    Other UE renderings & 20,963 & Paired scene renderings, forward only & A/C & None \\
    Real production & 3,844 & Raw footage $\leftrightarrow$ finished shot & A/B/C & Foreground-removed target frame (3,570) \\
    Semi-synthetic & 70,472 & Constructed video $\rightarrow$ original footage & A/B/C & Foreground-removed target frame (27,753) \\
    \midrule[1pt]
    Total & 105,191 & & & 41,235 eligible pairs \\
    \bottomrule[1.5pt]
  \end{tabular}
\end{table}

The real production subset contains 1,922 raw-to-finished pairs and their 1,922 reverse counterparts. With the Task A sampling policy that repeats each raw-to-finished example five times, the dataset yields 112,879 Task A records, 41,235 Task B records, and 105,191 Task C records, i.e., 259,305 task records built from the 105,191 video pairs. Training uses 49 consecutive native frames, spanning 0.97--2.05 seconds. Videos are trained at a pixel area of 399,360 with preserved aspect ratios, without enlarging smaller media.

\subsection{Pair Construction}

\begin{figure}[!htbp]
  \centering
  \includegraphics[width=\linewidth]{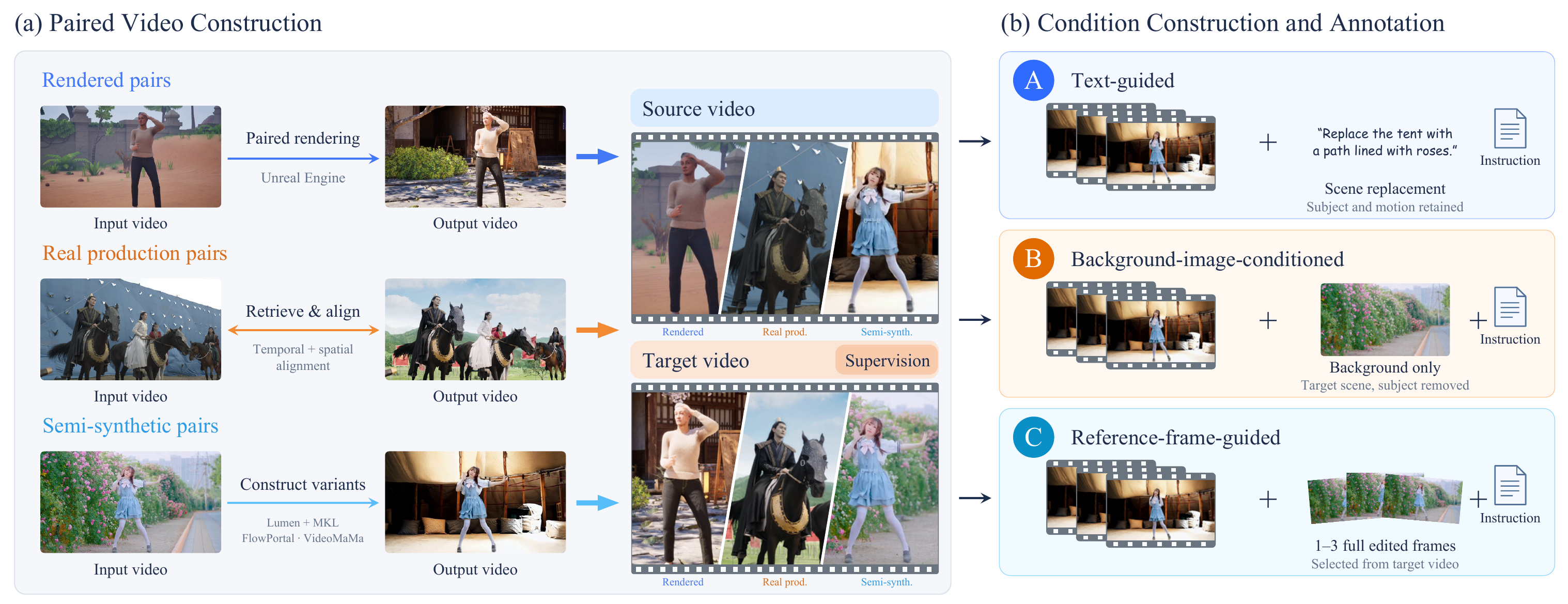}
  \caption{\textbf{Overview of the MoBack-100K construction pipeline.} (a) Video pairs are obtained through Unreal Engine rendering, retrieval and alignment of real production shots, and semi-synthetic video construction. Representative source--target pairs are shown for each source. (b) We annotate task-specific instructions and construct the corresponding conditions. Task A takes the source video and a textual instruction. Task B additionally takes a background image, while Task C takes one to three complete target frames at fixed frame indices.}
  \label{fig:data_pipeline}
\end{figure}

Fig.~\ref{fig:data_pipeline} illustrates the construction and annotation pipeline of MoBack-100K.

\paragraph{Rendered pairs.}
Unreal Engine (UE)~\cite{epicgames_unrealengine} renders paired videos with the same foreground motion in different background environments, providing controlled scene changes and exact temporal correspondence; the 9,912 pairs with background-only renderings additionally support Task B.

\paragraph{Real production alignment.}
For each green- or blue-screen shot, candidate finished shots are retrieved with the Qwen3-VL-Em\-bed\-ding model~\cite{li2026qwen3vlembedding} built on Qwen3-VL~\cite{bai2025qwen3}, and foreground DINOv3 features~\cite{simeoni2025dinov3} provide coarse temporal matches. SIFT matching~\cite{lowe2004distinctive} and RANSAC-based similarity transforms~\cite{fischler1981random} refine the temporal offset and spatial alignment, and acceptance checks on continuous overlap, geometric inliers, reprojection error, and motion consistency ensure that two clips are paired only when they contain the same performance. Both editing directions are used as training pairs, and the final pairs incorporate foreground lighting adjustments consistent with the composited backgrounds.

\paragraph{Semi-synthetic construction.}
For each original video from publicly available film clips and human-motion videos, we synthesize a counterpart with a new background through two complementary pipelines. The \emph{MKL pipeline} extracts the original foreground with VideoMaMa~\cite{lim2026videomama}, generates an initial background replacement with Lumen~\cite{zeng2025lumen}, and recolors the extracted foreground to match it using Monge--Kantorovich linear (MKL) color transfer~\cite{pitie2007linear} in LAB space, with temporally smoothed transfer parameters and feathered alpha compositing. Because the original foreground pixels and motion are composited back onto the generated scene, the subject's identity, details, and motion are preserved by construction. The \emph{FlowPortal pipeline} uses Gemini 3.1 Flash Image~\cite{gemini31flashimage2026} to replace the background of the first frame while preserving foreground structure and identity, then propagates the edit through the video with FlowPortal~\cite{gao2026flowportal} under edge and depth controls, retaining the original subject and motion.

\subsection{Filtering of Synthesized Videos}
\label{sec:suppl_filtering}

We filter the synthesized videos from both pipelines along the four criteria stated in Sec.~\ref{sec:data_pairs}: motion consistency, foreground identity, boundary quality, and lighting compatibility.

\paragraph{Motion consistency.}
Both pipelines preserve motion by construction: MKL composites the original foreground with its native motion, and FlowPortal retains the source motion while propagating the first-frame edit. We further verify the temporal alignment of each pair, keeping the native frame rate and frame-to-frame correspondence between the source and synthesized videos and discarding pairs with any temporal drift.

\paragraph{Foreground identity.}
Qwen3.8~\cite{qwen2026qwen38} rates the cross-video identity consistency between the source and synthesized foregrounds, and DINOv2~\cite{oquab2023dinov2} feature similarity serves as an auxiliary identity signal. A dedicated visual screening further removes clips in which people are added, deleted, duplicated, or replaced relative to the source, so that the foreground performance remains unchanged.

\paragraph{Boundary quality.}
A VLM critic rates the integration of the foreground--background boundary, complemented by an objective edge-band Sobel gradient measure. In the MKL pipeline, the compositing alpha is iteratively refined for up to three rounds based on the critic feedback until both the color and edge criteria pass.

\paragraph{Lighting compatibility.}
The critic also rates color and lighting harmony between the foreground and the new background. In the MKL pipeline, this rating is supported by the LAB distance between the recolored foreground and the Lumen reference.

\paragraph{Selection outcome.}
A candidate is retained only when it passes all four criteria. For the FlowPortal pipeline, 71.45\% of the generated candidates pass, and the MKL pipeline applies the same criteria during compositing.

\subsection{Reference Generation and Annotation}

\paragraph{Task B background images.}
The eligible UE subset uses frame zero of its corresponding target background-only render. For real production and semi-synthetic pairs, FLUX.2 Klein 9B~\cite{bfl2026flux2klein} removes the foreground subjects from selected target frames, and Gemini 3.8 Flash~\cite{google2026gemini38} assesses the candidates; each pair retains one eligible background image with its actual native frame index. Pairs without an eligible background image remain available for Tasks A and C.

\paragraph{Task C reference frames.}
The number, indices, and ordering of the one to three target reference frames are fixed before instruction annotation and reused during training, with each reference frame bound to its target video and temporal window. Reference counts follow the 50\%/25\%/25\% distribution described in App.~\ref{sec:suppl_stage2}. Gemini 3.8 Flash annotates the information missing from these particular reference frames, such as intermediate motion, visibility changes, or foreground relighting, using the complete target video as annotation evidence.

\paragraph{Instruction annotation and splits.}
Gemini 3.8 Flash inspects each source--target pair and generates the task-specific instructions: Task A instructions describe the target background and its temporal changes, while Task B and C instructions complement the background image or reference frames with motion, newly added content, and foreground relighting. The training--benchmark split groups related source--target clips, including reversed pairs, so that linked media stay on the same side of the split.

\paragraph{Structured prompt format.}
Following the named media-block prompt convention of MiniMax-H3 (Ref2VA)~\cite{minimax2026h3}, we format MoBack-100K and MoBack-Bench instructions into a structured multi-section template so that key conditioning information---media-to-role bindings, reference timestamps, preservation boundaries, and complementary edit details---is explicitly conveyed to the MLLM alongside the visual inputs (\texttt{<Video~1>} for the source video and \texttt{<Picture~$k$>} for the $k$-th visual reference):
(1)~\texttt{subject\_definitions} binds \texttt{<Video~1>} and lists the retained foreground subjects and actions, and for Tasks~B/C binds each \texttt{<Picture~$k$>} to its role---either the replacement background appearance in Task~B or an edited target keyframe with its exact sampled frame index and timestamp in Task~C;
(2)~\texttt{summary} states the task mode (\texttt{[video editing]}, \texttt{[video editing + reference generation]}, or \texttt{[video editing + keyframe completion]});
(3)~\texttt{retention\_analysis} specifies the invariants inherited from \texttt{<Video~1>} (foreground identity, geometry, motion, camera trajectory, and timing) and how the visual references apply;
(4)~\texttt{visual\_style} provides a video-grounded description of the target visual medium, palette, and lighting (omitted in concise prompts such as the feature-film clips); and
(5)~\texttt{detailed\_description} (\texttt{[Shot~1]}) supplies the target details not already provided by the source video and supplied references: target background, temporal changes, color/Log normalization, and foreground relighting in Task~A; background motion, relighting, and contact shadows complementing \texttt{<Picture~1>} in Task~B; and missing temporal evolution across unreferenced frames in Task~C.
External benchmarks (OpenVE-Bench and VBench text-to-video) retain their original plain-text prompts without reformatting.

\paragraph{Data release.}
Because the real production and semi-synthetic subsets are built from publicly available footage, we will conduct a copyright review of all source materials before releasing MoBack-100K and MoBack-Bench, and only content that passes this review will be released.

%% file: sec/experiments_supplement.tex
\section{Experimental Details and Additional Results}
\label{sec:suppl_experiments}

\subsection{Benchmark and Evaluation Details}

\paragraph{MoBack-Bench construction.}
MoBack-Bench contains 150 held-out directed source--target pairs shared by Tasks A and C, comprising 50 UE-rendered, 50 real green-screen production, and 50 semi-synthetic pairs from film clips and human-motion videos, selected for diversity in scenes, actions, camera motion, and lighting, and including challenging cases such as occlusion, shadows, and foreground--background interaction. Task A uses the source video and editing instruction; Task B uses the 50 UE pairs with frame zero of the paired background-only render as its single reference; Task C uses one, two, or three target reference frames (75, 44, and 31 pairs, respectively) at specified indices within the 49-frame evaluation window. Baselines use their native reference-conditioning interfaces. MoBack-Bench shares no video pairs with MoBack-100K, and related clips are grouped in the split so that reversed or related-source media stay on the same side.

\paragraph{OpenVE background-change protocol.}
Each of the 59 background-change cases of OpenVE-Bench~\cite{he2025openve} supplies a source video and an editing instruction, without visual references. We follow the original evaluation dimensions---instruction compliance (Ins), consistency and detail fidelity (Cons), and visual quality and stability (VQ), each scored from 1 to 5, with Overall as their mean---and replace Gemini 2.5 Pro with Gemini 3.8 Flash~\cite{google2026gemini38} as the evaluator. Scores are averaged equally across cases.

\paragraph{MLLM perceptual scoring.}
Gemini 3.8 Flash evaluates five dimensions independently on an anchored 1--5 scale: 5 denotes fully successful with no visible defect, 4 successful with minor localized defects, 3 usable but with obvious moderate errors, 2 major failures, and 1 severe failure. Condition adherence (CA) measures compliance with the instruction and applicable visual references; the evaluator first lists each explicit edit as a requirement and marks it satisfied, partial, or failed with evidence frame indices. Foreground preservation (FP) assesses identity, clothing structure, anatomy, expression, pose, props, and geometry relative to the source, while allowing requested illumination changes. Foreground--background harmony (FH) assesses lighting direction, color temperature, contact shadows, perspective, and boundary integration, including the absence of green spill or halos. Visual quality (VQ) assesses sharpness, texture, material appearance, deformation, and artifacts. Temporal consistency and motion preservation (TM) assesses flicker, texture popping, appearance drift, source-motion preservation, and coherent background dynamics; a moving source turned static is a failure, while static source regions may validly remain static.

Scoring uses two calls per video. The static call receives eight synchronized source--output frame pairs at native indices $\{0,7,14,21,27,34,41,48\}$, plus the actual conditioning timestamps for Task C, and scores CA, FP, FH, and VQ. The temporal call receives all 49 consecutive source--output frame pairs with frame indices and scores TM. For Tasks B/C, the evaluator additionally receives the actual reference images and their temporal indices: a Task B reference specifies the target background, and a Task C reference specifies a complete edited frame at its associated time. No ground-truth video is supplied to the evaluator. The evaluator runs at temperature 0, and the five scores remain separate, without an aggregate MLLM score. We complement these scores with reference-free objective metrics (DINO-P and PCK), paired-target metrics (PSNR, SSIM, and LPIPS), and an independent human preference study (App.~\ref{sec:suppl_user_study}), which corroborate the MLLM-based comparison.

\paragraph{Source-person appearance preservation.}
DINO-P is the mean cosine similarity between corresponding DINOv2 ViT-B/14~\cite{oquab2023dinov2} patch features in the source and output, with the source resized to the output geometry. Source-person masks are obtained with YOLO11x-seg~\cite{yolo11_ultralytics}, and patches with at least 75\% source-person coverage are retained. Patch similarities are averaged within each sampled frame and then across the eight static frames. Scoring regions are defined solely from the source.

\paragraph{Source-motion preservation.}
We use the offline CoTracker3 model~\cite{karaev2024cotracker3} to track up to 64 points sampled within the source-person mask at frame zero. Source and output are tracked independently from the same initial coordinates over all 49 frames. For point $i$ at time $t$, we compare displacement vectors relative to frame zero, normalized by the tracking-frame diagonal $d$:
\begin{equation}
e_{i,t}=\frac{\big\|\Delta p^{\mathrm{out}}_{i,t}-\Delta p^{\mathrm{src}}_{i,t}\big\|_2}{d},
\quad \Delta p_{i,t}=p_{i,t}-p_{i,0}.
\end{equation}
PCK@2\% is the percentage of source-visible point--time observations for which the output point is also visible and $e_{i,t}\leq0.02$. Frame zero is excluded because its correspondence is imposed by initialization, and output tracking loss counts as failure. Dynamic-point PCK, displacement error, and visibility coverage are reported as additional diagnostics.

\paragraph{Paired-target reconstruction.}
LPIPS~\cite{zhang2018perceptual} uses the calibrated AlexNet network on corresponding complete output and target frames at matched resolution, without foreground masking. Scores are averaged over evaluated frames within each video. Task B uses all 49 frames; Task C excludes every supplied reference frame from LPIPS, PSNR, and SSIM, so that the scores measure how well the reference appearance propagates to the remaining frames. PSNR uses RGB mean squared error pooled over the evaluated pixels and frames, and SSIM is averaged over frames.

\paragraph{Aggregation and auxiliary measures.}
Each metric yields one value per video, followed by an equal-weight mean over the videos within each task. Tasks A, B, and C are reported separately. Face-ID is restricted to real-person faces.

\subsection{Human Preference Study}
\label{sec:suppl_user_study}

We conduct a human preference study with 20 participants on 54 MoBack-Bench examples, 18 per task. For Tasks A and C, six examples are drawn from each source (UE renders, real green-screen footage, and semi-synthetic videos); Task B uses 18 UE examples with background references. The comparison covers all methods in Table~\ref{tab:moback_bench}, with eight candidates for Task A, six for Task B, and five for Task C.

For each example, participants see the source video and editing instruction, together with the target background image for Task B and the edited reference frames with their timestamps for Task C. They view the 49-frame outputs in synchronized playback, with method names hidden and display order randomized, and rank the outputs from best to worst by how well each replaces the background as requested, preserves the subject's appearance and motion, blends the subject into the new scene, and remains visually coherent throughout the clip. MoBack-Turbo receives the most first-place votes in all three tasks, followed by MoBack-Base (Table~\ref{tab:moback_user_study}).

\input{sec/user_study_table}

\subsection{Baseline Configurations}

\paragraph{Coverage and conditioning.}
Sparkle~\cite{zeng2026sparkle} and Editto (Ditto)~\cite{bai2026scaling} participate in Task A; FlowPortal~\cite{gao2026flowportal} and Kiwi-Edit~\cite{lin2026kiwi} participate in Tasks A/B; ID-V2V~\cite{xu2026id} participates in Task C; MiniMax-H3 (Ref2VA)~\cite{minimax2026h3} and Bernini~\cite{liu2026bernini} participate in Tasks A/B/C. All Task A baselines are also included on OpenVE background change. We use the released Sparkle model, which is fine-tuned from the instruction-only Stage-2 Kiwi-Edit checkpoint. For Task B, the supplied image is explicitly identified as a background reference. Wan 3.0~\cite{alibaba2026wan3} is available only as a commercial API, so we include it in the qualitative comparisons on selected clips; it receives the same instruction and, for Tasks B and C, the same reference images through its reference-image interface, with reference timestamps specified in the prompt.

MiniMax-H3 (Ref2VA) receives the source video together with one background reference for Task B or all supplied edited reference frames for Task C, with reference timestamps specified in the prompt through its native reference-conditioning interface. On all three tasks, we run the official Ref2VA weights with the official inference configuration (50 sampling steps, 768-pixel short side). Its native 24-FPS output is sampled at the 49 source timestamps for evaluation. Because ID-V2V only supports first-frame conditioning, it receives the edited target first frame (frame~0) through its native first-frame interface, whereas MoBack, MiniMax-H3, and Bernini receive the benchmark's one to three target reference frames at the specified indices (such as those shown in Figs.~\ref{fig:suppl_task_c} and~\ref{fig:suppl_commercial}). Bernini receives reference images through its native image-conditioning interface, with timestamps specified in the prompt. Supplied reference frames are excluded from each method's primary Task C reconstruction metrics.

\subsection{Additional Qualitative Comparisons}
\label{sec:suppl_qualitative}

Figures~\ref{fig:suppl_task_a}--\ref{fig:suppl_commercial} compare all methods on MoBack-Bench under text guidance (Task A), background-image guidance (Task B), and temporally indexed edited-frame guidance (Task C). Each figure shows three source clips, with all methods evaluated on the same clip and displayed at the same source timestamps. Across the three tasks, the baselines most often retain parts of the source background, deviate from the supplied references, or alter the subject, whereas both MoBack variants follow the guidance while preserving the foreground performance; per-example observations are given in the captions. Figure~\ref{fig:suppl_openve} applies the text-guided comparison to the background-change subset of OpenVE-Bench. To examine generalization, Figure~\ref{fig:suppl_film} applies MoBack-Turbo to feature-film clips that appear in neither MoBack-100K nor the two benchmarks.

\subsection{Video Results}
\label{sec:suppl_video}

Our project page provides a synchronized video comparison for each example in Figs.~\ref{fig:suppl_task_a}--\ref{fig:suppl_t2v_spatial}. For MoBack-Bench, the videos show how the edit and foreground motion evolve over the 49-frame evaluation window. It also includes the OpenVE-Bench edits, the feature-film edits, and matched-seed text-to-video generations before and after vision-based KD. In addition, we provide 24 further MoBack-Bench results of both MoBack variants (nine for Task A, six for Task B, and nine for Task C) covering all three data sources, together with the full video of the failure case in Fig.~\ref{fig:suppl_foliage}.

\subsection{MoBack-Turbo versus MoBack-Base}
\label{sec:suppl_turbo_analysis}

In Tables~\ref{tab:moback_bench} and~\ref{tab:openve_background}, the four-step MoBack-Turbo performs on par with the 20-step MoBack-Base. This is consistent with prior findings that distribution-matching distillation can match or exceed its multi-step teacher~\cite{yin2024improved}, since it trains the student to match the output distribution of the guided teacher rather than to reproduce its sampling trajectories. The target-fidelity metrics (PSNR, SSIM, and LPIPS) of the two variants remain nearly identical.

\subsection{Additional Quantitative Results}

\paragraph{Text-to-video alignment.}
Table~\ref{tab:suppl_vbench_full} reports the full 16-dimension VBench~\cite{huang2024vbench} comparison summarized in Sec.~\ref{sec:expr_ablation}, evaluated before background-replacement training. KD yields the largest gains on multiple objects (34.41$\rightarrow$64.24) and spatial relationships (38.11$\rightarrow$59.30), and also improves object class, human action, and scene understanding, bringing the semantic score from 61.03 to 72.58 and the total score to 82.61, comparable to native umT5 (82.30). Multi-task pre-training alone increases the dynamic degree, and KD retains most of this gain while restoring compositional semantics. Figures~\ref{fig:suppl_t2v_animals} and~\ref{fig:suppl_t2v_spatial} show matched-seed examples for multiple objects and spatial relationships.

\paragraph{Foreground and motion diagnostics.}
Table~\ref{tab:baseline_auxiliary} measures how well each method preserves the source subjects. Mask IoU measures overlap between source and edited person masks. Face-ID and face match measure identity similarity and matching coverage for eligible real-person faces. Dynamic PCK, normalized displacement error, and tracking visibility measure motion preservation.

\begin{table}[!ht]
  \centering
  \caption{\textbf{Full VBench comparison of the text-conditioning branches before background-replacement training.} ``umT5'' is the native text encoder; ``Multi'' and ``Multi+KD'' are the MLLM branch after multi-task pre-training and after additional vision-based knowledge distillation. Within each row, bold and underlined values indicate the best and second-best scores, respectively.}
  \label{tab:suppl_vbench_full}
  \small
  \renewcommand{\arraystretch}{1.10}
  \setlength{\tabcolsep}{6pt}
  \begin{tabularx}{0.72\textwidth}{l*{3}{Y}}
    \toprule[1.2pt]
    Dimension & umT5 & Multi & Multi+KD \\
    \midrule[0.6pt]
    Subject consistency & 94.94 & \textbf{95.23} & \underline{95.06} \\
    Background consistency & \underline{96.61} & 95.73 & \textbf{97.67} \\
    Temporal flickering & \textbf{99.47} & \underline{98.99} & \textbf{99.47} \\
    Motion smoothness & 97.79 & \underline{97.90} & \textbf{98.01} \\
    Aesthetic quality & \underline{65.72} & 62.55 & \textbf{65.90} \\
    Imaging quality & \underline{66.37} & 62.60 & \textbf{66.75} \\
    Dynamic degree & 61.67 & \textbf{77.78} & \underline{73.89} \\
    \midrule[0.4pt]
    Object class & \textbf{89.05} & 70.22 & \underline{87.97} \\
    Multiple objects & \textbf{72.47} & 34.41 & \underline{64.24} \\
    Human action & \textbf{89.60} & 73.80 & \underline{88.60} \\
    Color & 86.87 & \textbf{90.62} & \underline{90.36} \\
    Spatial relationship & \textbf{73.43} & 38.11 & \underline{59.30} \\
    Scene & \textbf{43.78} & 35.09 & \underline{43.74} \\
    Appearance style & \underline{23.06} & \textbf{23.36} & 22.85 \\
    Temporal style & \textbf{25.48} & 20.48 & \underline{22.59} \\
    Overall consistency & \textbf{26.81} & 22.36 & \underline{24.57} \\
    \midrule[0.4pt]
    \rowcolor{tableours}Quality score & \underline{83.73} & 83.63 & \textbf{85.12} \\
    \rowcolor{tableours}Semantic score & \textbf{76.56} & 61.03 & \underline{72.58} \\
    \rowcolor{tableours}\textbf{Total score} & \underline{82.30} & 79.11 & \textbf{82.61} \\
    \bottomrule[1.2pt]
  \end{tabularx}
\end{table}

\begin{table}[!ht]
  \centering
  \caption{\textbf{Foreground preservation and motion tracking on MoBack-Bench.} Bold and underlined values indicate the best and second-best results within each task, respectively. Face match and visibility are percentages; dynamic PCK uses the same 2\% diagonal threshold as PCK. Displacement error is normalized by the frame diagonal. Face-ID and face match apply only to real-person footage and are omitted for the UE-only Task B subset.}
  \label{tab:baseline_auxiliary}
  \small
  \renewcommand{\arraystretch}{1.12}
  \setlength{\tabcolsep}{4pt}
  \begin{tabularx}{\textwidth}{l*{6}{Y}}
    \toprule[1.2pt]
    \multirow{2}{*}[-0.5ex]{Method} & \multicolumn{3}{c}{Foreground preservation} & \multicolumn{3}{c}{Motion tracking} \\
    \cmidrule[0.5pt](lr){2-4} \cmidrule[0.5pt](l){5-7}
     & Mask IoU$\uparrow$ & Face-ID$\uparrow$ & Face match$\uparrow$ & Dynamic PCK$\uparrow$ & Disp. error$\downarrow$ & Visibility$\uparrow$ \\
    \midrule[0.6pt]
    \rowcolor{tablegroup}\multicolumn{7}{c}{\textit{Task A: Text-guided background replacement}} \\
    \midrule[0.4pt]
    Sparkle & 0.7700 & 0.4086 & 92.43 & 82.19 & 0.0031 & 88.02 \\
    FlowPortal & 0.5265 & 0.4724 & 82.08 & 60.83 & 0.0199 & 85.42 \\
    MiniMax-H3 (Ref2VA) & 0.5207 & 0.6824 & 73.94 & 51.03 & 0.0213 & 90.42 \\
    Kiwi-Edit & 0.7666 & 0.4911 & 91.20 & 86.11 & 0.0036 & 92.62 \\
    Editto (Ditto) & 0.5365 & 0.2802 & 74.97 & 73.91 & 0.0080 & 87.71 \\
    Bernini & 0.7975 & 0.8032 & 93.34 & 88.32 & 0.0032 & 94.09 \\
    \rowcolor{tableours}\textbf{MoBack-Base (Ours)} & \underline{0.8600} & \underline{0.8607} & \underline{95.63} & \underline{91.21} & \underline{0.0017} & \underline{94.92} \\
    \rowcolor{tableours}\textbf{MoBack-Turbo (Ours)} & \textbf{0.8847} & \textbf{0.8814} & \textbf{98.14} & \textbf{93.67} & \textbf{0.0015} & \textbf{96.11} \\
    \midrule[0.6pt]
    \rowcolor{tablegroup}\multicolumn{7}{c}{\textit{Task B: Background-image-conditioned background replacement}} \\
    \midrule[0.4pt]
    FlowPortal & 0.3308 & --- & --- & 43.53 & 0.0295 & 79.54 \\
    MiniMax-H3 (Ref2VA) & 0.3397 & --- & --- & 53.59 & 0.0166 & 87.91 \\
    Kiwi-Edit & 0.6900 & --- & --- & 81.98 & \underline{0.0046} & 90.21 \\
    Bernini & 0.6080 & --- & --- & 80.07 & 0.0073 & 88.32 \\
    \rowcolor{tableours}\textbf{MoBack-Base (Ours)} & \textbf{0.8365} & --- & --- & \underline{87.73} & \textbf{0.0025} & \textbf{94.63} \\
    \rowcolor{tableours}\textbf{MoBack-Turbo (Ours)} & \underline{0.8298} & --- & --- & \textbf{89.37} & \textbf{0.0025} & \underline{94.29} \\
    \midrule[0.6pt]
    \rowcolor{tablegroup}\multicolumn{7}{c}{\textit{Task C: Reference-frame-guided background replacement}} \\
    \midrule[0.4pt]
    MiniMax-H3 (Ref2VA) & 0.6696 & 0.6489 & 89.35 & 71.37 & 0.0118 & 92.76 \\
    ID-V2V & 0.8673 & 0.7894 & \underline{97.57} & 89.45 & 0.0022 & 93.35 \\
    Bernini & 0.7402 & 0.7160 & 94.80 & 77.25 & 0.0087 & 91.66 \\
    \rowcolor{tableours}\textbf{MoBack-Base (Ours)} & \textbf{0.8701} & \underline{0.8546} & 95.89 & \underline{91.34} & \textbf{0.0013} & \underline{94.93} \\
    \rowcolor{tableours}\textbf{MoBack-Turbo (Ours)} & \underline{0.8699} & \textbf{0.8552} & \textbf{97.99} & \textbf{91.83} & \underline{0.0014} & \textbf{95.18} \\
    \bottomrule[1.2pt]
  \end{tabularx}
\end{table}

%% file: sec/user_study_table.tex
\begin{table}[!ht]
  \centering
  \caption{\textbf{Human preference on MoBack-Bench.} User Pref. is the percentage of first-place votes across 360 rankings per task (20 participants, 18 examples each).}
  \label{tab:moback_user_study}
  \small
  \renewcommand{\arraystretch}{1.12}
  \setlength{\tabcolsep}{6pt}
  \begin{tabularx}{0.66\textwidth}{Xc}
    \toprule[1.2pt]
    Method & User Pref. (\%)$\uparrow$ \\
    \midrule[0.6pt]
    \rowcolor{tablegroup}\multicolumn{2}{c}{\textit{Task A: Text guidance}} \\
    \midrule[0.4pt]
    Sparkle~\cite{zeng2026sparkle} & 3.33 \\
    FlowPortal~\cite{gao2026flowportal} & 0.28 \\
    MiniMax-H3~\cite{minimax2026h3} & 1.11 \\
    Kiwi-Edit~\cite{lin2026kiwi} & 0.00 \\
    Editto (Ditto)~\cite{bai2026scaling} & 0.00 \\
    Bernini~\cite{liu2026bernini} & 11.67 \\
    \rowcolor{tableours}\textbf{MoBack-Base (Ours)} & \underline{39.72} \\
    \rowcolor{tableours}\textbf{MoBack-Turbo (Ours)} & \textbf{43.89} \\
    \midrule[0.6pt]
    \rowcolor{tablegroup}\multicolumn{2}{c}{\textit{Task B: Background image guidance}} \\
    \midrule[0.4pt]
    FlowPortal~\cite{gao2026flowportal} & 0.28 \\
    MiniMax-H3~\cite{minimax2026h3} & 3.61 \\
    Kiwi-Edit~\cite{lin2026kiwi} & 0.00 \\
    Bernini~\cite{liu2026bernini} & 14.17 \\
    \rowcolor{tableours}\textbf{MoBack-Base (Ours)} & \underline{35.83} \\
    \rowcolor{tableours}\textbf{MoBack-Turbo (Ours)} & \textbf{46.11} \\
    \midrule[0.6pt]
    \rowcolor{tablegroup}\multicolumn{2}{c}{\textit{Task C: Reference frame guidance}} \\
    \midrule[0.4pt]
    MiniMax-H3~\cite{minimax2026h3} & 3.61 \\
    ID-V2V~\cite{xu2026id} & 0.28 \\
    Bernini~\cite{liu2026bernini} & 6.39 \\
    \rowcolor{tableours}\textbf{MoBack-Base (Ours)} & \underline{41.94} \\
    \rowcolor{tableours}\textbf{MoBack-Turbo (Ours)} & \textbf{47.78} \\
    \bottomrule[1.2pt]
  \end{tabularx}
\end{table}

%% file: sec/qualitative_supplement.tex
\clearpage
\newcommand{\suppqualpage}[3]{%
  \begin{figure}[p]
    \centering
    \includegraphics[width=\linewidth,height=0.81\textheight,keepaspectratio]{figures/supplement_qualitative/#1.pdf}
    \caption{#3}
    \label{#2}
  \end{figure}
  \clearpage
}

\suppqualpage{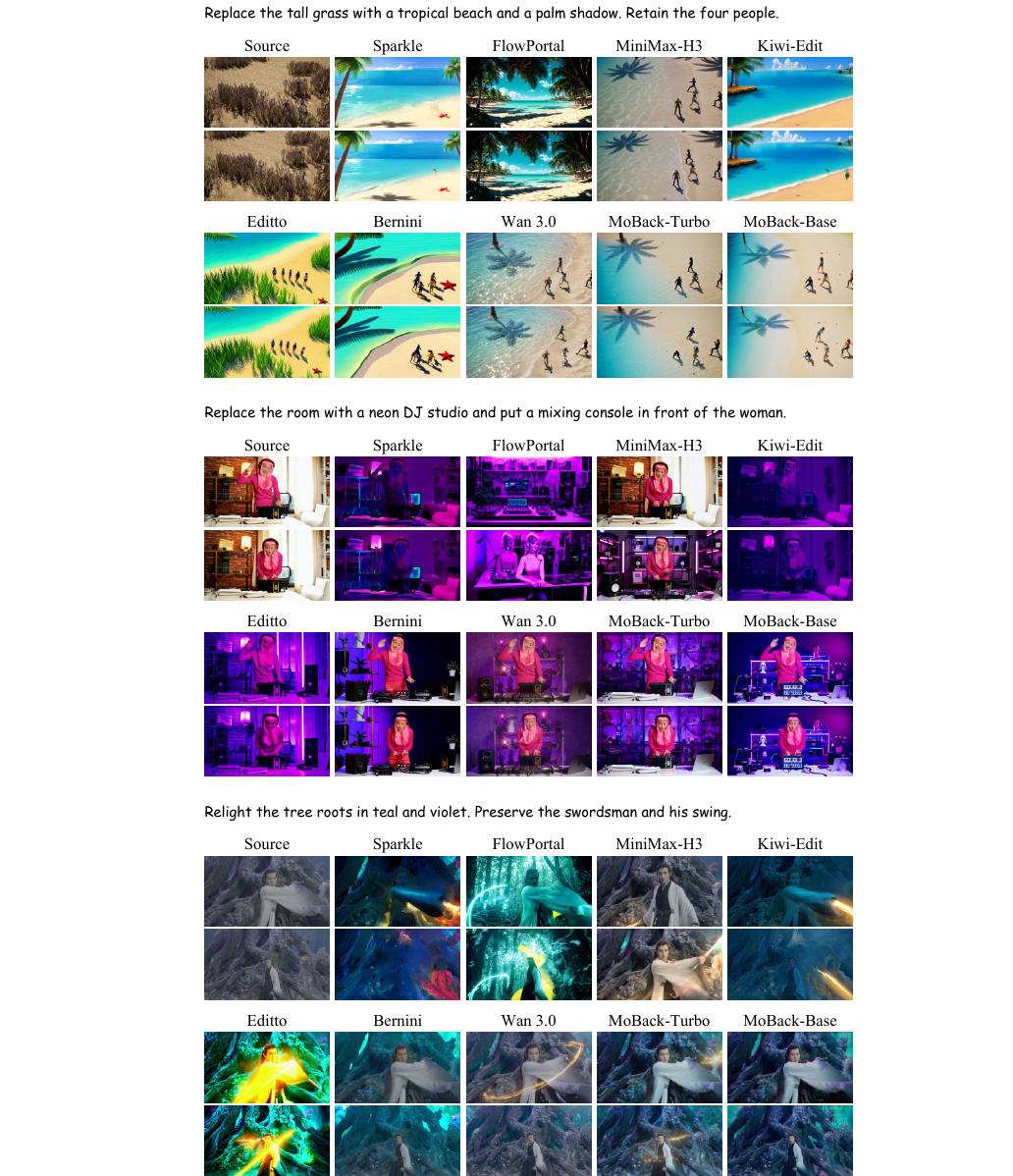}{fig:suppl_task_a}
  {\textbf{Text-guided background replacement on MoBack-Bench (Task A).}
  Each clip shows two frames for all methods. In the beach edit, Sparkle, FlowPortal, and Kiwi-Edit drop the four walking people, and Editto and Bernini rearrange them under a different camera view, whereas both MoBack variants keep the people and the aerial viewpoint while adding the requested palm shadow. In the DJ studio edit, MiniMax-H3 retains the domestic room at frame~8 and Sparkle darkens the performer, while both MoBack variants retain her pink outfit and raised hand in the neon studio. In the sword scene, both MoBack variants preserve the raised sleeve at frame~8 and the lowered arm in the wider view at frame~46. MiniMax-H3 shows the swing at frame~46, and FlowPortal replaces the tree-root set with a forest.}

\suppqualpage{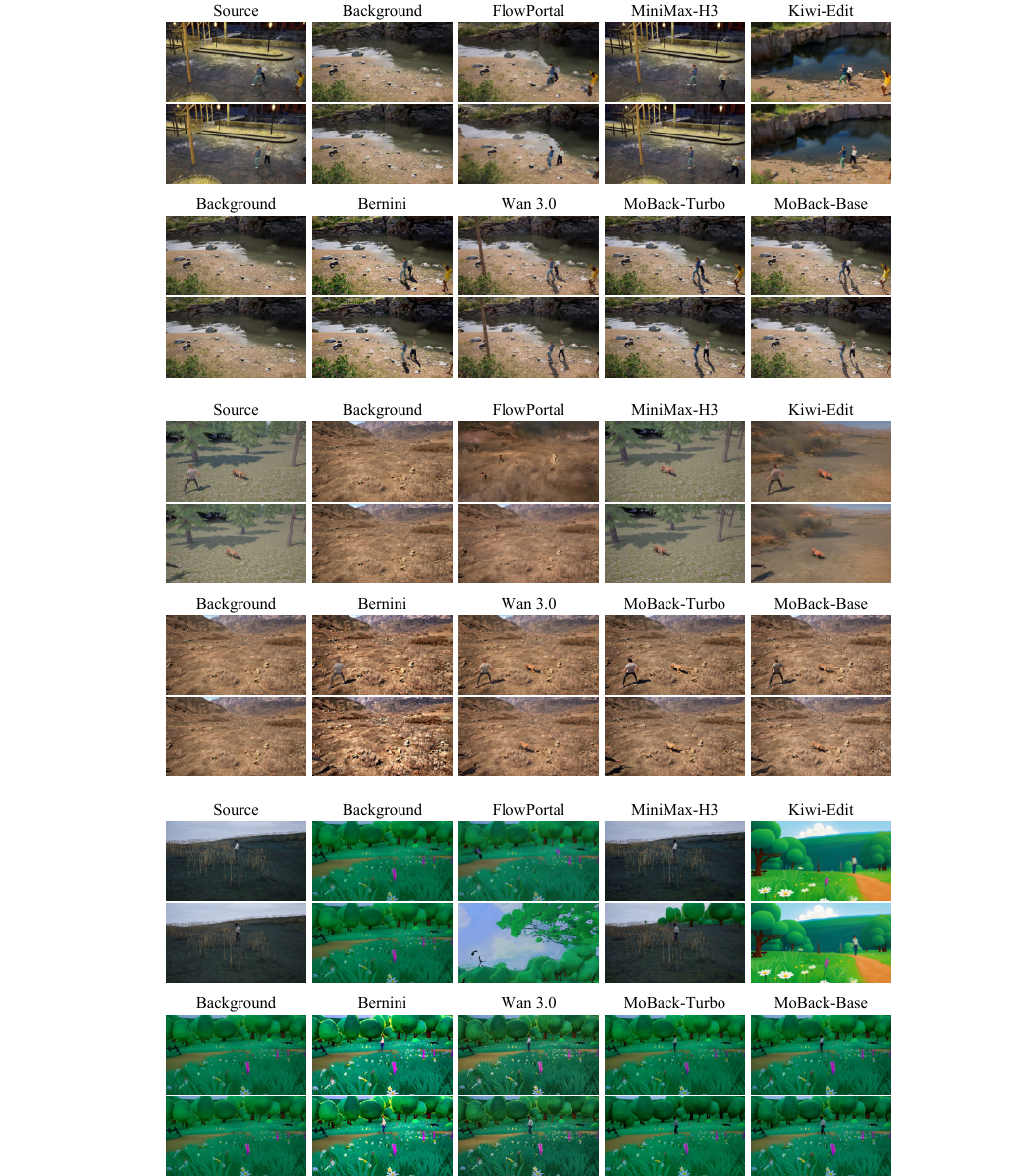}{fig:suppl_task_b}
  {\textbf{Background-image guidance on MoBack-Bench (Task B).}
  The upper group begins with the source and the supplied background, and the lower group repeats the background for comparison. MiniMax-H3 retains the source background in all three scenes, and Kiwi-Edit synthesizes a layout different from the reference. In the rocky-terrain scene, FlowPortal loses the athlete and Bernini loses the tiger running alongside him. In the meadow scene, FlowPortal departs from the reference in the later frame. Both MoBack variants reproduce the supplied background while preserving the performers.}

\suppqualpage{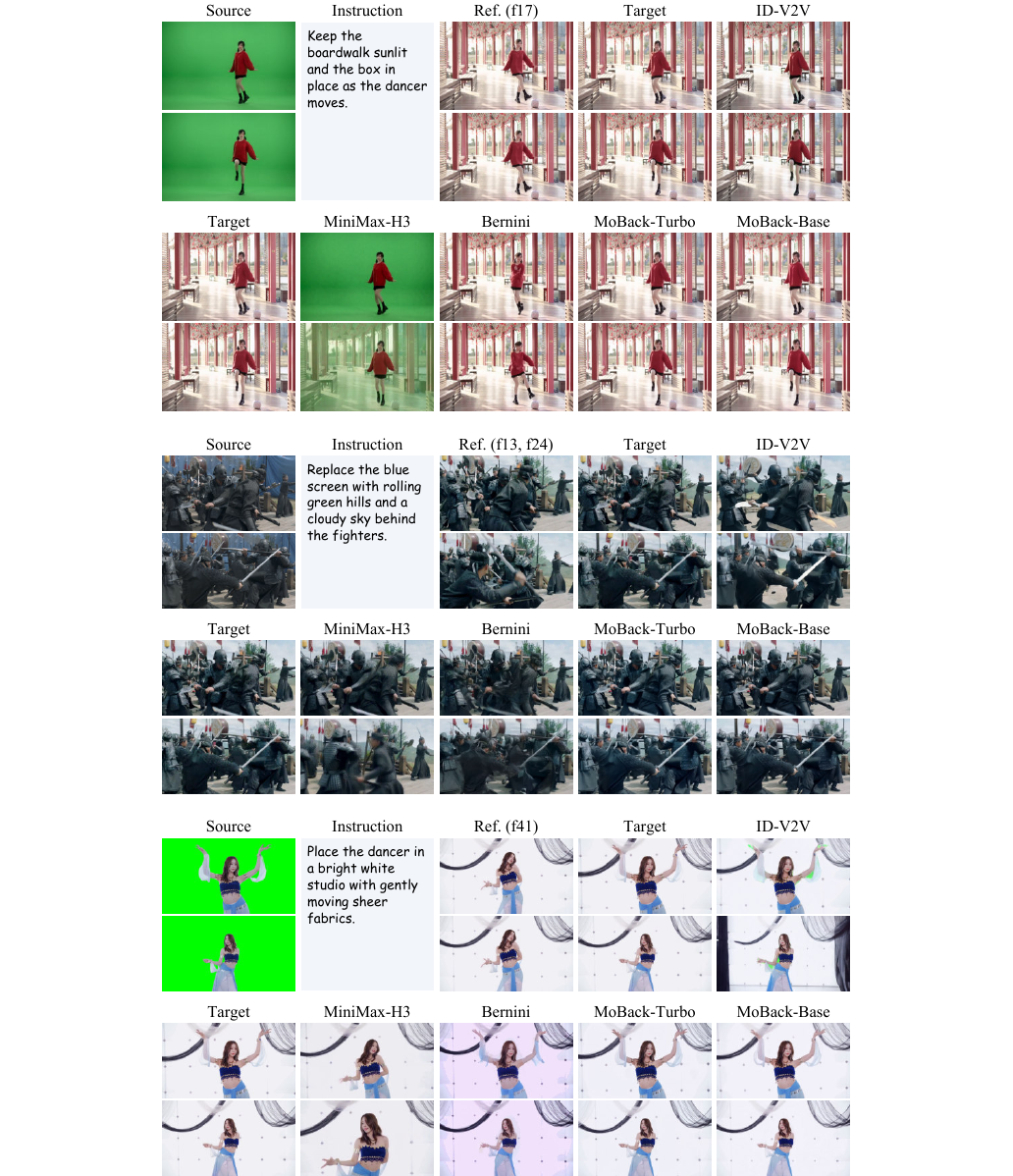}{fig:suppl_task_c}
  {\textbf{Edited-frame guidance on MoBack-Bench (Task C).}
  In each clip, the upper group shows the source, a shortened editing instruction, the supplied reference frames, the paired target, and ID-V2V, and the lower group repeats the target for comparison; all panels show the same two times. In the boardwalk clip, MiniMax-H3 retains the green screen at frame~34, while MoBack preserves the dancer's raised knee at frame~48. In the fight scene, MoBack keeps the horizontal staff and the actors' positions aligned with the target. In the studio clip, ID-V2V introduces a dark curtain at the left edge and Bernini tints the white studio purple, whereas MoBack keeps the bright studio of the references.}

\suppqualpage{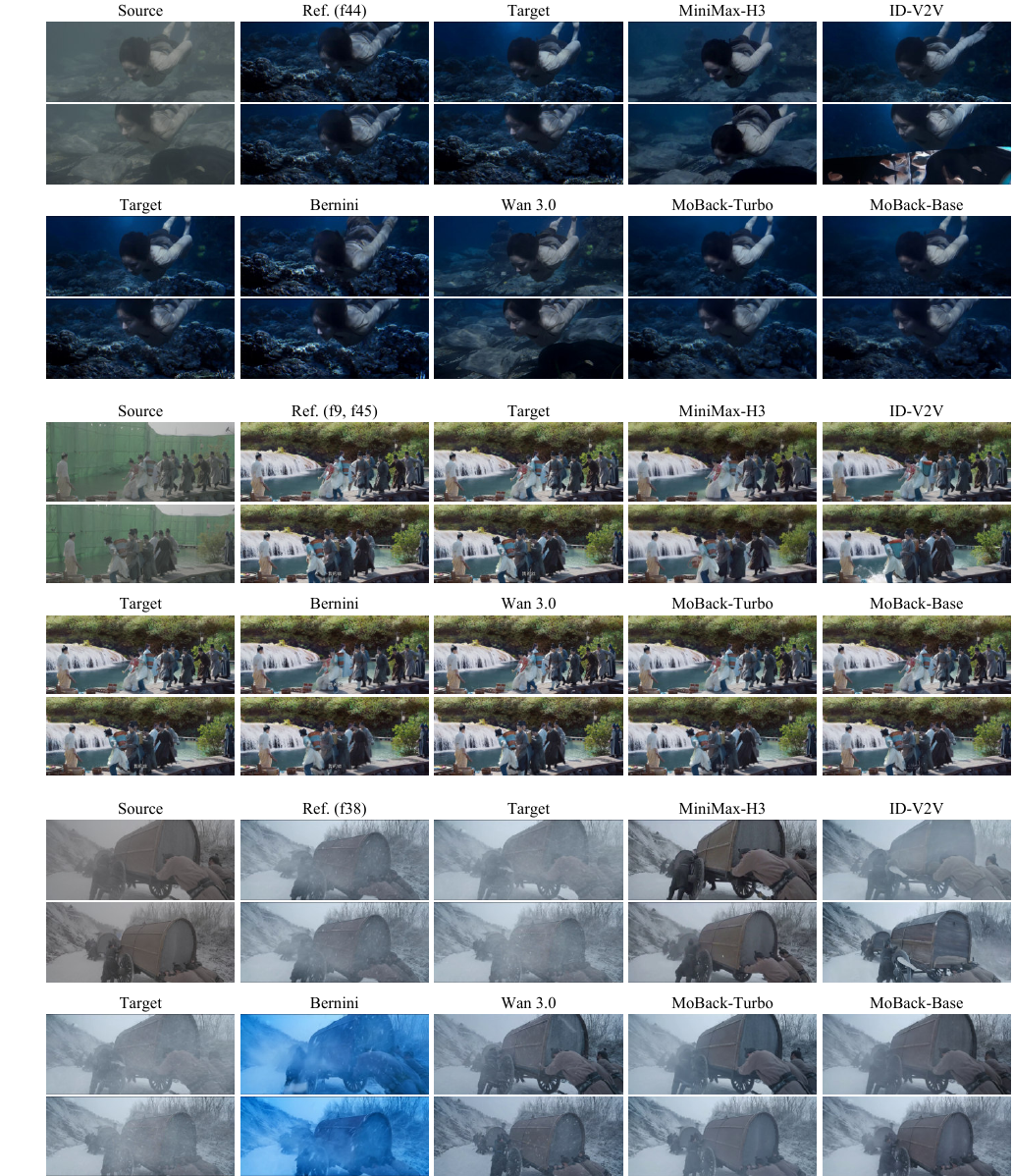}{fig:suppl_commercial}
  {\textbf{Background propagation beyond the edited reference frames (Task C).}
  In each clip, the upper group shows the source, the supplied reference frames, the paired target, MiniMax-H3, and ID-V2V, and the lower group repeats the target for comparison. All displayed times fall outside the supplied reference frames. In the underwater scene, MiniMax-H3 and Wan~3.0 fall back to the gray source rocks in the later frame and ID-V2V shows a visual break, whereas both MoBack variants carry the coral texture and deep-blue water of the references to the unreferenced frames. In the snow scene, Bernini shifts the color tone to a saturated blue and MiniMax-H3 keeps the clear source appearance, while MoBack reproduces the snowy haze of the references.}

\suppqualpage{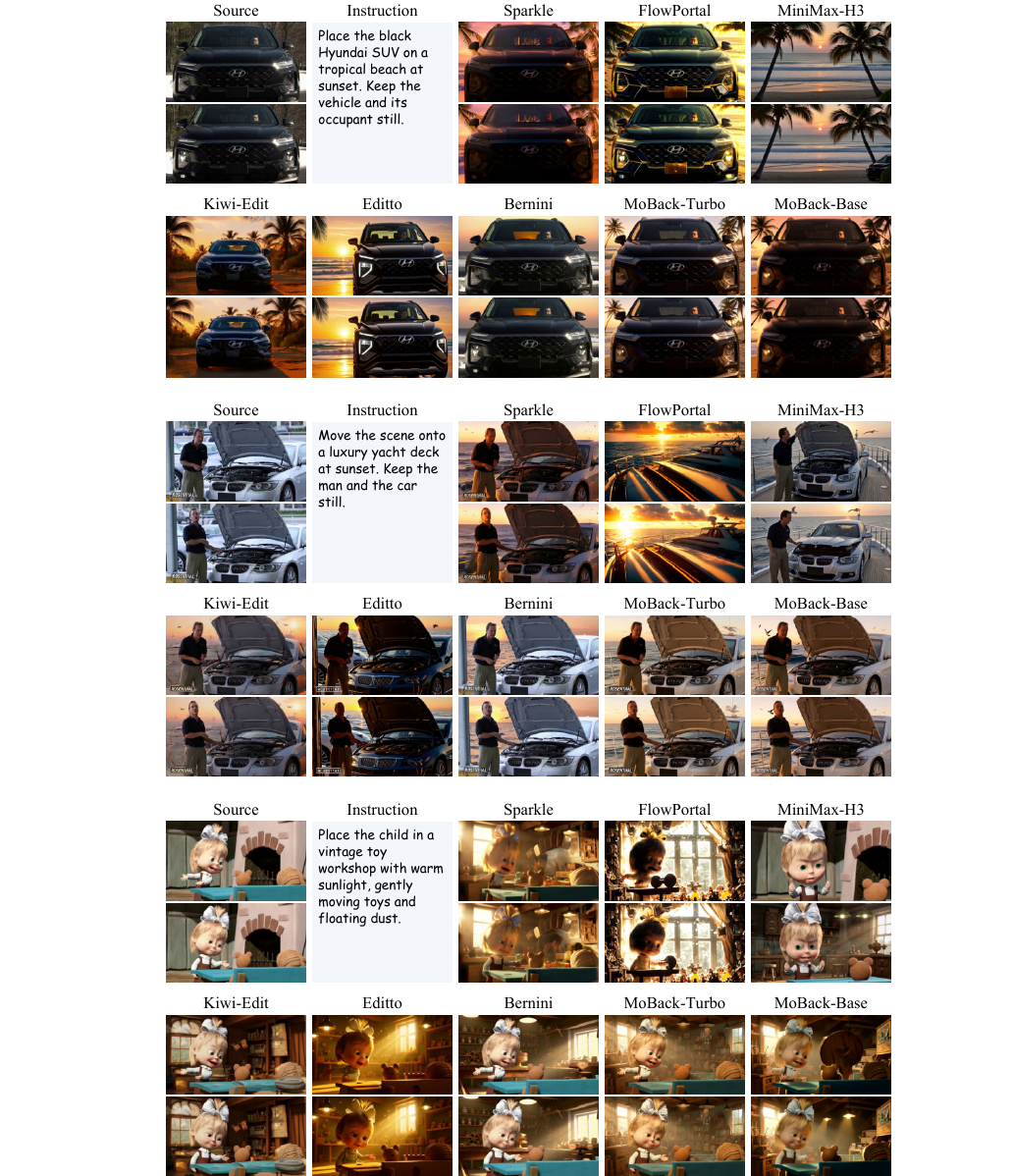}{fig:suppl_openve}
  {\textbf{Text-guided background change on OpenVE-Bench.}
  The edits place a black SUV on a beach at sunset, a person and a car on a yacht deck, and a child in a vintage toy workshop. In the beach example, MiniMax-H3 removes the vehicle along with the source background. Both MoBack variants retain the SUV, including the windshield and hood, in the edited scene.}

\suppqualpage{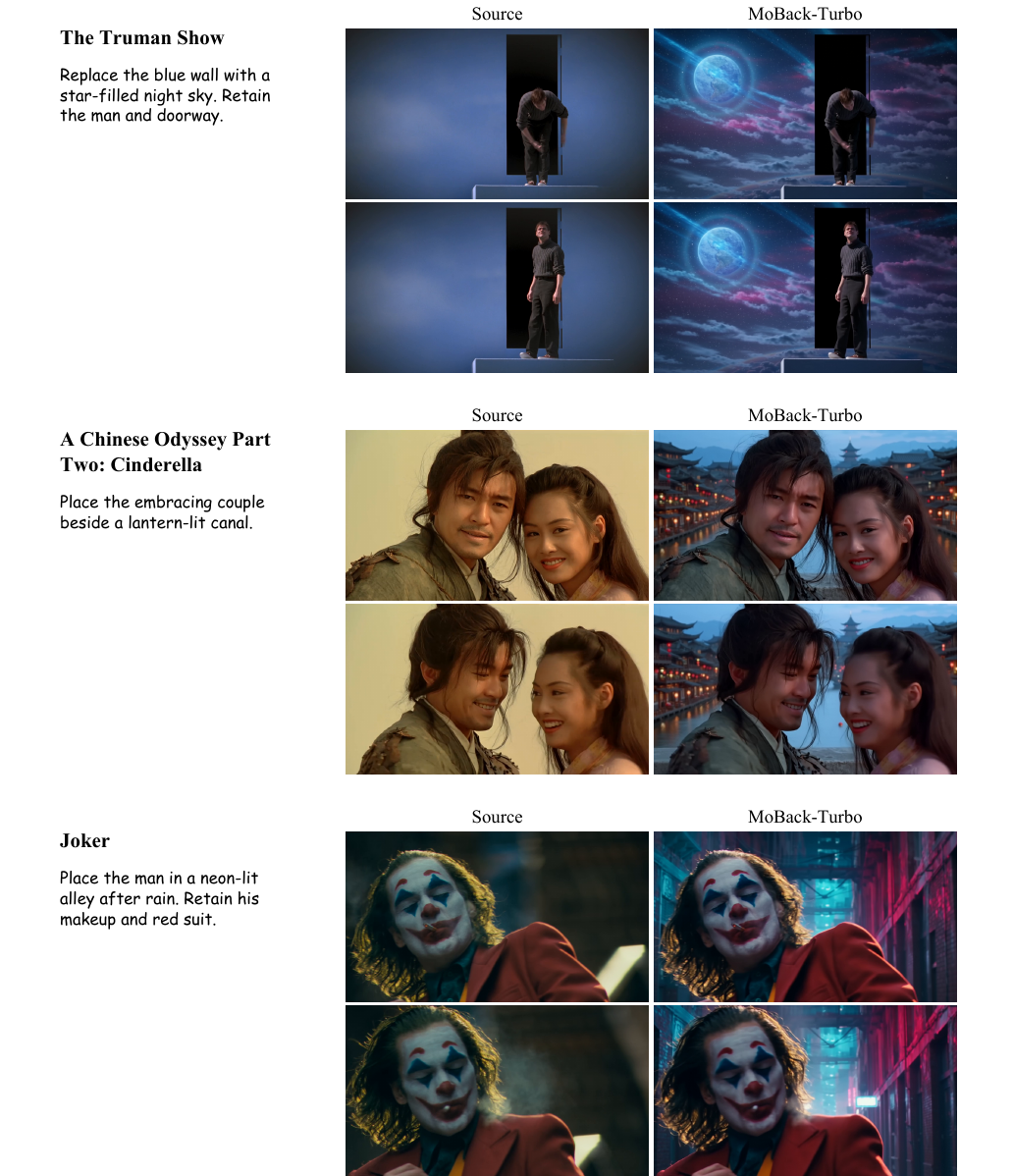}{fig:suppl_film}
  {\textbf{Generalization beyond the benchmarks.}
  MoBack-Turbo edits three feature-film clips using text guidance; none of these clips appears in MoBack-100K, MoBack-Bench, or OpenVE-Bench. In \emph{The Truman Show}, the wall behind Truman becomes a starry sky as he bows. In \emph{A Chinese Odyssey Part Two: Cinderella}, the couple appear beside a lantern-lit canal. In \emph{Joker}, a neon-lit alley changes the light around the character's face and red suit. Each pair of rows shows the first and last frames of the edit. The clips are used solely for research illustration.}

\suppqualpage{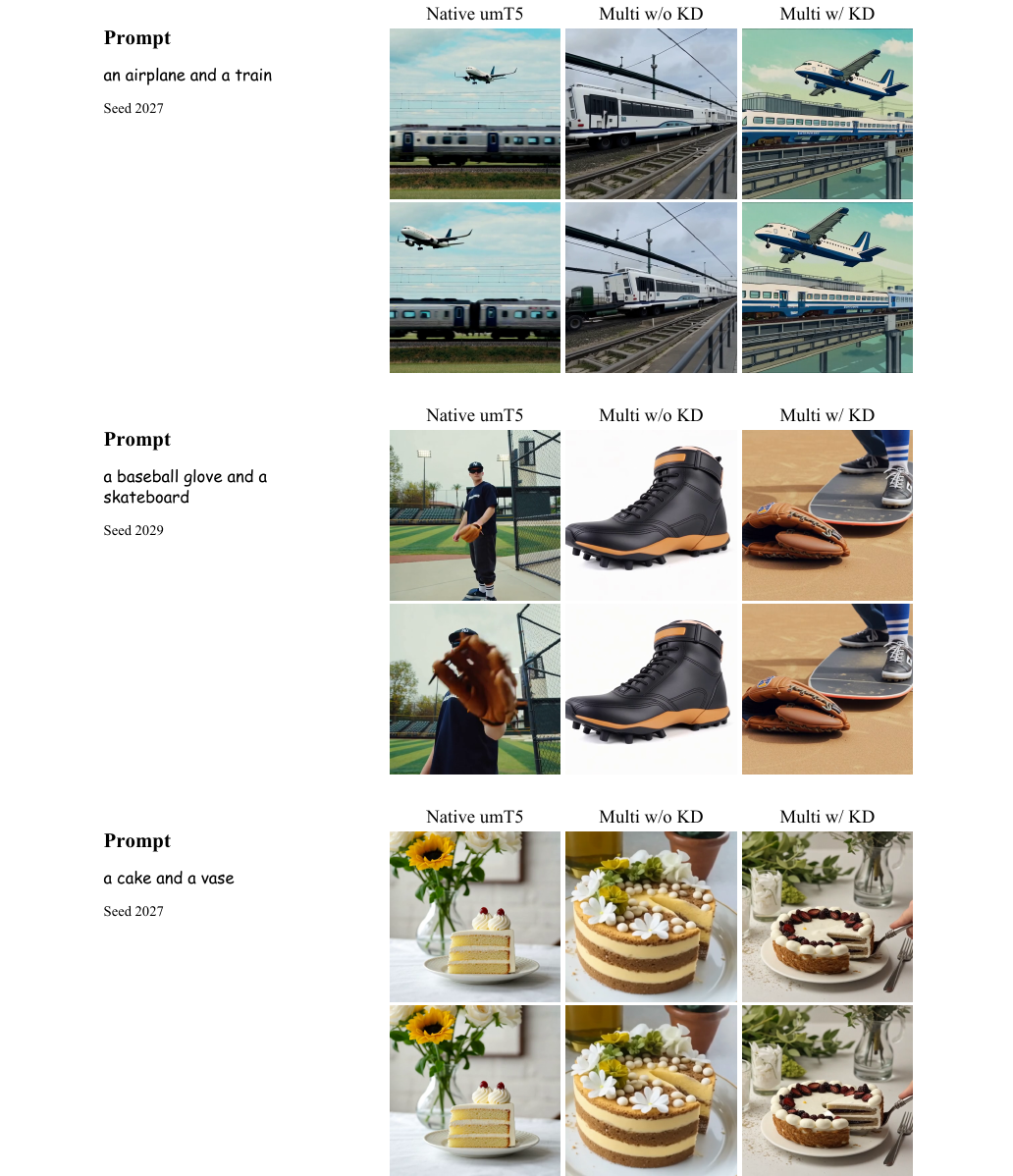}{fig:suppl_t2v_animals}
  {\textbf{Text-to-video generation on VBench with two requested objects.}
  Each row compares the same frame across the native umT5, multi-task, and distilled multi-task branches at a matched seed. With vision-based knowledge distillation (KD), the airplane and train appear together, the baseball glove lies beside the skateboard, and a glass vase stands behind the cake. Without KD, the first clip shows only the train, and the second shows a boot.}

\suppqualpage{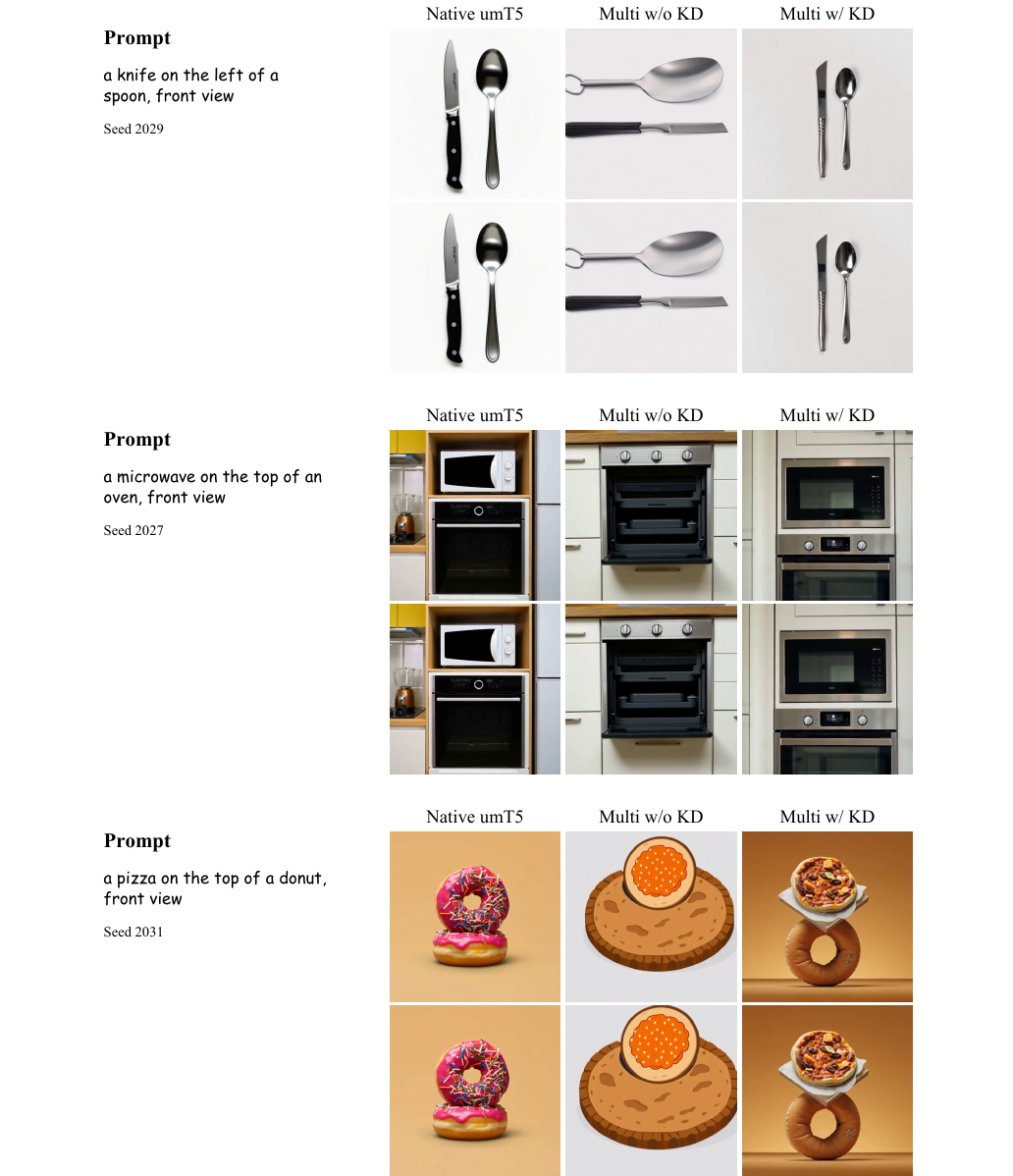}{fig:suppl_t2v_spatial}
  {\textbf{Text-to-video generation on VBench with spatial relations.}
  The first prompt requests a knife to the left of a spoon. Without KD, the knife lies below the spoon. With KD, the two utensils appear side by side in the requested order. In the other two examples, the distilled branch places the microwave above the oven and the pizza above the donut. All three branches use the same prompt, seed, and frame indices within each comparison.}